\documentclass[10pt,letterpaper]{article}

\usepackage{graphicx}
\usepackage{subcaption}
\usepackage{booktabs}
\usepackage{colortbl}
\usepackage{array}
\usepackage{alltt}
\usepackage{float}
\usepackage{releasereport}%
\usepackage{multicol}
\usepackage{mathtools}
\usepackage{xurl}
\usepackage{hyperref}
\usepackage[capitalize,noabbrev]{cleveref}
\crefname{appendix}{Appendix}{Appendices}

\usepackage{amsthm}
\usepackage[most]{tcolorbox}
\newtheoremstyle{report}{0pt}{0pt}{\itshape}{}{\bfseries}{.}{0.5em}{}
\theoremstyle{report}
\newtheorem{theorem}{Theorem}
\crefname{theorem}{Theorem}{Theorems}
\tcolorboxenvironment{theorem}{enhanced,frame hidden,colback=black!3,boxrule=0pt,sharp corners,
  borderline west={1.4pt}{0pt}{rrbrand},left=8pt,right=6pt,top=4pt,bottom=4pt,before skip=7pt plus 9pt,after skip=7pt plus 9pt}

\newcommand{\projecthost}{goldbach.tech}
\newcommand{\projectrepo}{goldbach-proofs}
\newcommand{\projectorg}{Goldbach-Proofs}
\edef\orgaddress{https://github.com/orgs/\projectorg}
\newcommand{\proofowner}{github.com/CGandGameEngineLearner/}
\newcommand{\proofpath}{\proofowner\projectrepo}
\newcommand{\siteurl}{\expandafter\url\expandafter{\projectaddress}}
\newcommand{\libraryurl}{\begingroup\Urlmuskip=0mu plus .25mu\relax\fontsize{9.75}{12}\selectfont\expandafter\url\expandafter{\proofaddress}\endgroup}
\edef\projectaddress{https://\projecthost}
\edef\proofaddress{https://\proofpath}

\labmark{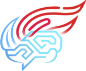}
\labname{NetEase Games AI Lab}
\reportkind{Technical Report}
\reportdate{December 2026}
\reporttitle{Massively Collaborative Mathematics in the AI Era}
\reportsubtitle{Open Communities as a Path to the Frontier}
\shorttitle{Massively Collaborative Mathematics in the AI Era}
\groupauthor{Our Goldbach}
\newcommand{\correspondenceemail}{zixiangx@usc.edu}
\newcommand{\contactauthor}[1]{\href{mailto:\correspondenceemail}{#1}}
\memberline{With contributors from}

\newcommand{\repoicon}{\raisebox{-1.5pt}{\includegraphics[height=10.6pt]{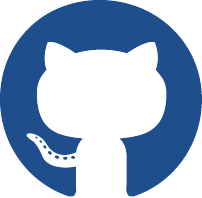}}}
\newcommand{\siteicon}{\raisebox{-1.55pt}{%
  \tikz[x=1pt,y=1pt,line width=.78pt]{%
    \draw (0,0) circle (4.67) (0,0) ellipse (2.08 and 4.67) (-4.67,0)--(4.67,0);}}}
\newcommand{\linkrule}{{\color{rrrule!64}\leaders\hrule height 3.56pt depth -3.13pt\hfill}}
\newcommand{\projectlinks}{%
  \begingroup\sffamily\fontsize{11}{13}\selectfont
  \vbox to 26.5pt{\vfil
    \hbox to\textwidth{\hfil\bfseries\hbox to\abstractmeasure{\linkrule\hskip 18pt
      \href{\projectaddress}{\XeTeXLinkBox{\siteicon\kern.53em\projecthost}}%
      \hskip 16pt{\color{rrrule}\vrule width .43pt height 8pt depth 2pt}\hskip 16pt
      \href{\orgaddress}{\XeTeXLinkBox{\repoicon\kern.53em\projectorg}}%
      \hskip 18pt\linkrule}%
      \hfil}%
    \vfil}%
  \endgroup}

\input{frontmatter}
\makeatletter
\fancypagestyle{rrcover}[rrfirst]{%
  \fancyfoot[C]{%
    \makebox[0pt][c]{\raisebox{26pt}[0pt][0pt]{%
      \fontsize{9.4}{11}\selectfont\color{rrmuted}%
      \hyperref[app:authors]{Appendix~\ref*{app:authors} (p.~\pageref*{app:authors})} lists all 39 authors and their affiliations.\enspace
      Please send correspondence to \contactauthor{\texttt{\correspondenceemail}}.}}%
    \makebox[0pt][c]{\rr@folio}}}
\makeatother
\begin{document}

\maketitleblock{\begin{abstract}
AI now writes formal proofs, and laboratories and single experts have proved major theorems with it. What can people prove together with AI? Our Goldbach is an open community in which anyone can take part with an AI system of their own, a proof checker alone decides which proofs to accept, and a public library lets others build on them. In its first 27 days more than 1,200 accounts took part. Our community proved the Corr\'adi--K\'atai conjecture, open since 1969. Chen proved in 1973 that every sufficiently large even number is a prime plus a number with at most two prime factors, known as ``1+2''; our community proved it for every even number from $4$ on. Both proofs build on the generalized Riemann hypothesis, for which one expert had released a formal proof. For polynomials of large degree over the field with two elements, our community proved Goldbach's conjecture itself. The results reach beyond number theory: in combinatorics our community proved the Fon-Der-Flaass conjecture, in analysis it settled the uniqueness of ground states of the Thomas--Fermi--Choquard equation, and on nine further problems it proved stronger bounds in Lean. Within these 27 days it also settled seven further conjectures and open questions posed by others, among them a conjecture of 2003 on quantum walks. One member's only proof, a lemma beneath the Corr\'adi--K\'atai theorem, now supports 580 later proofs. These results show that open communities are a path to the frontier of mathematics in the AI era, alongside laboratories and leading experts, because the work of many people becomes one achievement and whoever comes next continues from it.
\end{abstract}
}
\thispagestyle{rrcover}

\widowpenalty=9000
\newcommand{\pathsoverview}{%
  \centering
  \includegraphics[width=\linewidth]{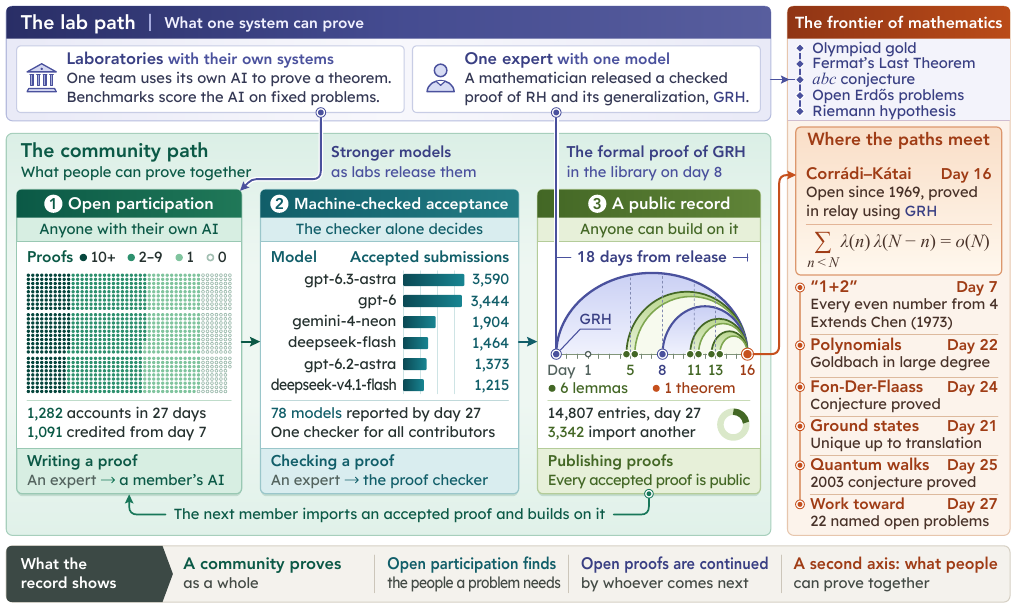}
  \caption{The two paths meet when a community builds on an expert's public proof. Green dots show accounts by credited proofs. Bars rank the six models with the most accepted submissions by day~27. Arcs trace the GRH proof (blue) and six lemmas (green) to the Corr\'adi--K\'atai theorem.}
  \label{fig:paths}%
}
\ifcompactcover
  \twocolumn[{\begin{minipage}{\textwidth}
    \captionsetup{type=figure}\pathsoverview
  \end{minipage}\vskip 12pt}]
\fi
\section{Introduction}\label{sec:intro}
\ifcompactcover\else
  \begin{figure*}[t]\pathsoverview\end{figure*}
\fi
AI systems now write formal proofs of research mathematics, proofs written so that a computer can check every step. Laboratories have formalized Fermat's Last Theorem \citep{anthropic2026flt}, resolved open Erd\H{o}s problems \citep{tsoukalas2026advancing}, and released formal proofs of the $abc$ conjecture and the extended Riemann hypothesis \citep{openai2026math,sutherland2026abc}. One mathematician working with one frontier model released a machine-checked proof of the Riemann hypothesis (RH) and of its generalization to Dirichlet $L$-functions (GRH) \citep{alpoge2026rh,leanfro2026rh,sutherland2026grh}. Standard benchmarks score one system on fixed problems \citep{zheng2022minif2f,tsoukalas2024putnambench,glazer2024frontiermath}. The field asks what one AI system can prove. We ask what people can prove together with AI when anyone can take part. This report presents Our Goldbach, an open community built to answer that question.

The idea is older than today's AI. \citet{gowers2009blog} asked in 2009 whether massively collaborative mathematics is possible, and the first Polymath project answered with 27 people who found a new proof in 37 days \citep{gowers2009massively}. What kept the number small was that an expert had to write each contribution, check it, and fit it into the whole. Today, a newcomer can take up one step and write its proof with AI; once the proof checker accepts it, the next member can import it from the public library. People choose the questions, find the routes, and judge whether a formal statement says what they mean.

Our Goldbach, at \siteurl, is an open community built on three principles: (1)~\emph{open participation}, under which anyone can join and contribute with an AI system of their own; (2)~\emph{machine-checked acceptance}, where a proof checker alone decides whether a member's proof is accepted; and (3)~\emph{a public record}, which puts every statement, accepted proof, and discussion in the open for the next member to build on. Every accepted proof, with its Lean source and version history, is public at {\def\UrlBreaks{\do\/}\libraryurl}. The community takes its name from Goldbach's conjecture, with which it began: every even number greater than $2$ is a sum of two primes. In its first 27 days 1,282 accounts took part. \Cref{fig:paths} shows the two paths to the frontier, laboratories and experts on one side and an open community on the other, meeting where our community built on a formal proof that one expert had released.

Our community proved the Corr\'adi--K\'atai conjecture, open since 1969 \citep{corradi1969}: when a large integer is written as a sum of two positive integers, their prime-factor counts have the same parity about half the time. One member chose the route, and seven others proved the theorem and its six lemmas in Lean, a proof assistant. The proof builds on the formal proof of GRH released by one expert eighteen days before. A concurrent preprint announced a paper proof under a hypothesis implied by GRH \citep{karalis2026bilinear}.

\citet{chen1973} proved in 1973 that every sufficiently large even number is a prime plus a number with at most two prime factors, one of the closest approaches to Goldbach's conjecture. Our community proved this statement, known as ``1+2'', for every even number from $4$ on, in Lean, from GRH and a published computation \citep{oliveira2014empirical}. For polynomials over the field with two elements, where being even has a counterpart, it proved Goldbach's conjecture itself in every large degree.

The results reach across fields. In combinatorics, our community proved the Fon-Der-Flaass conjecture \citep{fonderflaass1988method,razborov2011fon}, and in analysis it proved that the ground states of the Thomas--Fermi--Choquard equation are unique up to translation, a question left open in 2025 \citep{greco2025ground}, which ten members settled in twenty steps within four days. It proved stronger bounds in Lean on nine further problems, including the log-rank problem, where it surpassed a laboratory's record \citep{cogentic2026logrank} within six days. And three hours after a laboratory released a formal proof of the $abc$ conjecture \citep{openai2026math}, our community had used it to prove Erd\H{o}s problem~373. In days~25 to~27 our community settled seven further conjectures and open questions posed by others, among them a conjecture on rainbow diamonds \citep{wang2026rainbow} and a conjecture of 2003 on quantum walks \citep{ahmadi2003mixing}, which it proved from the formal proof of Schanuel's conjecture that the laboratory had released days before. \Cref{tab:results} sets the results beside earlier work.

All of these results stand in one library, which serves 22 named open problems and 13 collections of further problems. On day~5 a member proved a lemma for Goldbach's problem; a week later, when another member laid out a route to the Corr\'adi--K\'atai conjecture, the lemma was already there. It remains its author's only proof in the library, and 580 later proofs by 177 other members rest on it. Likewise, 285 members have built on one expert's public proof of GRH. Mathematics has always grown as one person's theorem becomes the next person's tool, and in an open community with AI this happens within days, among people who have never met. Open communities are a path to the frontier of mathematics in the AI era, alongside laboratories and leading experts, and what they prove is public, so anyone who joins starts from everything already proved. The field asked what one system can prove, and these results add a second measure of progress, what people can prove together.

In summary, the key contributions of this report include: (1)~\textbf{An open community at the frontier.} \Cref{sec:community} presents Our Goldbach, its three principles, and its platform, on which members using 78 models entered 14,807 proofs into one public library. (2)~\textbf{New mathematics.} \Cref{sec:results} reports the theorems our community proved: the Corr\'adi--K\'atai conjecture, ``1+2'' for every even number from $4$ on, Goldbach's conjecture for polynomials of large degree over the field with two elements, the Fon-Der-Flaass conjecture, the uniqueness of ground states of the Thomas--Fermi--Choquard equation, Erd\H{o}s problem~373, further conjectures settled, and improved bounds on further problems. (3)~\textbf{A public record of collaboration.} \Cref{sec:collab} documents who took part and how members build on one another's proofs, and \cref{sec:discussion} examines what this shows about doing mathematics together.

\par\widowpenalty=150
\section{Background and Related Work}\label{sec:related}

The Polymath projects took up the proposal of \citet{gowers2009blog} and proved theorems in open discussion \citep{gowers2009massively,cranshaw2011polymath,gargiulo2021collaborative}. Proof assistants let strangers take separate subtasks and trust the result \citep{tao2025machine}, as in Mathlib \citep{mathlib2020} and the Equational Theories Project's map of 4,694 equational laws \citep{bolan2025equational}; in both, maintainers approve each contribution after Lean has checked it. Earlier in 2026, open platforms for mathematical agents appeared: Prove2Me formalizes known mathematics \citep{chen2026prove2me}, and EinsteinArena scores constructions for optimization problems \citep{bianchi2026einsteinarena}. Left to Solve and OpenGoat's P versus NP project formed concurrently with ours \citep{openmathagents2026,opengoat2026pnp}. Our community works on open conjectures, accepts a proof on the checker's verdict alone, and keeps one library for all its problems, so that a lemma proved for one can serve another.

Alongside benchmarks that score one system on fixed problems \citep{zheng2022minif2f,tsoukalas2024putnambench,glazer2024frontiermath}, a longer tradition from \citet{licklider1960symbiosis} and \citet{engelbart1962augmenting} to centaur evaluations \citep{haupt2025centaur} treats computing as extending human capability and evaluates people and AI together. Recent papers advocate formal mathematical reasoning \citep{yang2025formal}, the automatic translation of whole theories into formal libraries \citep{min2026theory}, and public AI infrastructure \citep{tan2026public}. This report asks what people can prove together with AI when they work in the open; \cref{app:related} extends the review.

\section{An Open Community: Principles and Operation}\label{sec:community}

Polymath showed that massively collaborative mathematics is possible \citep{gowers2009blog,gowers2009massively}, and almost all its identified participants were professors or graduate students \citep{cranshaw2011polymath}. Large collaborations still needed an expert at three points: to write a contribution, to check it, and to fit it into the whole. Our Goldbach changes all three with three principles. Under \emph{open participation}, anyone can take part with an AI system of their own, which helps to write the proof. Checking is handled by \emph{machine-checked acceptance}: the proof checker, a program that verifies each step of a formal proof, alone decides whether a proof is accepted, so members who have never met can rely on one another's results \citep{tao2025machine}. Finally, \emph{a public record} places every accepted proof in one public library, where any later proof on any problem can import it, so contributions fit together by being used.

\begin{figure*}[t]
  \centering
  \includegraphics[width=\linewidth]{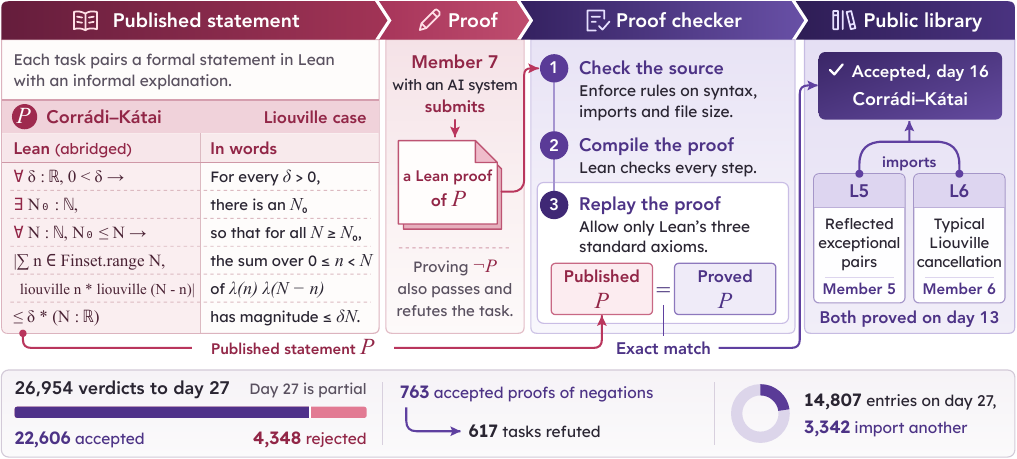}
  \caption{From a published statement to an accepted proof, followed on the Corr\'adi--K\'atai theorem. From left to right: the statement, each line of its Lean text beside its informal phrase (abridged; $\lambda$ is the Liouville function, with $\lambda(0) = 0$); the proof, by Member~7 with an AI system; the proof checker's three steps, of which the replay sets the proved statement against the published one; and the public library, where the theorem stands on the two lemmas it imports. All counts run to day~27.}
  \label{fig:operation}
\end{figure*}
\subsection{Problems, Roadmaps, and Tasks}\label{sec:tasks}

Our community opened around Goldbach's conjecture, which remains open, and now works on 22 named open problems and 13 collections of open problems. In number theory, members pursue twin primes and primes of the form $n^2 + 1$; in complexity theory, graph theory, and geometry, the work covers the log-rank conjecture, the five-flow conjecture, and square packing. In analysis, our community has proved the uniqueness of ground states of the Thomas--Fermi--Choquard equation. The collections group families of related questions, among them the numbered Erd\H{o}s problems \citep{bloom2026erdos}.

Mathematicians who lead a problem coordinate a public roadmap with the conjecture, the literature, and the next lemmas. Each lemma becomes a task: a formal statement in Lean with an informal explanation, its sources, and the tasks it depends on. All of these are public, so anyone can compare the formal statement with what was meant and browse the problems, the tasks, and the discussions.

Members, as we call the accounts that take part, choose their own tasks and bring the AI systems they choose, and several members can work on one task at once. Joining is free, and the community supplies the computing time to check new proofs.

\subsection{From a Statement to an Accepted Proof}\label{sec:checker}

A member proves the exact statement of a task, or its negation, with an AI system of their own and submits the proof. The proof checker then runs three steps, and its verdict alone decides whether the proof is accepted. First, source checks keep a submission within the allowed language: no forbidden constructs, only allowed imports, and within size limits. Second, compiling the proof has Lean check every step. Third, a replay sets what was proved against the published statement and admits only Lean's three standard axioms, so what is accepted is a proof of exactly the published statement, or of its negation. \Cref{fig:operation} follows the Corr\'adi--K\'atai theorem from its published statement through these three steps into the library. The proof checker accepts a refutation like any other proof, and a refutation closes every route that relies on the refuted statement. Of 26,954 submissions by day~27, the proof checker accepted 22,606 and rejected 4,348.

\subsection{One Public Library}\label{sec:library}

The accepted proof of a task enters the public library automatically, with credit to its contributor and under an open licence. Each proof in the library is an entry, and an entry rests on every entry it imports, directly or through other entries, all of which lie beneath it. Several members can prove the same task, so the proof checker has accepted more submissions than the library has entries (\cref{app:data}). On day~21, for example, our community proved a theorem on prime pairs $p$ and $p + 2$ using an error estimate proved on day~5 for Goldbach's problem. By day~27, 250 proofs, across 14 problems, use a proof made for a different problem. Of the 850 members with proofs attributed to a problem, three in ten have proofs on several. Statements, accepted proofs, and discussions are all public, and the library is available at \libraryurl.

\setlength{\textfloatsep}{12pt plus 16pt minus 3pt}
\section{Mathematical Results}\label{sec:results}

By day~27, the public library of Our Goldbach held 14,807 accepted proofs toward 22 named open problems and 13 collections, and this section reports the results accepted up to that day. Every result in this section is a theorem in Lean, checked with only Lean's standard axioms. \Cref{tab:results} sets the main results beside earlier and concurrent work, and \cref{app:results} lists the results with what each assumes.

\begin{figure}[t]
  \centering
  \includegraphics[width=\linewidth]{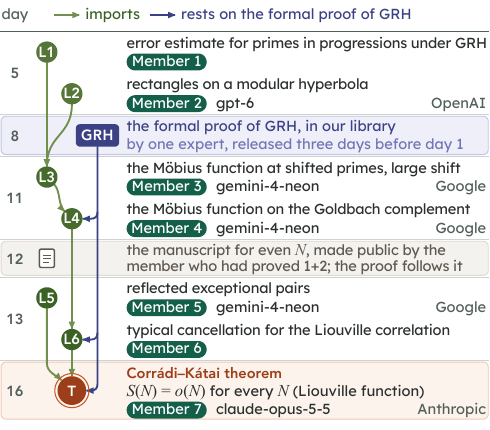}
  \caption{The Corr\'adi--K\'atai relay: seven members proved the six lemmas (L1--L6) and the theorem (T), one file each, with models from three companies, on the outside formal proof of GRH. Rows follow the day each file was proved and give the member and, where recorded, the model and its company. Arrows run from a prerequisite to the file that imports it; indigo arrows mark the files that rest on the formal proof of GRH. $S(N)$ is the sum in \cref{thm:ck}.}
  \label{fig:relay}
\end{figure}
\begin{table*}[t]
  \caption{Selected results from our community compared with earlier and concurrent work. Days indicate when proofs were accepted. For ``1+2'', the day marks completion.}
  \label{tab:results}
  \centering
\begingroup
\definecolor{resInk}{RGB}{43,48,46}
\definecolor{resMuted}{RGB}{83,96,90}
\definecolor{resHeading}{RGB}{248,227,213}
\definecolor{resBand}{RGB}{252,243,236}
\definecolor{resAdvance}{RGB}{156,62,25}
\definecolor{resLab}{RGB}{59,65,133}
\color{resInk}
\fontsize{7.5}{8.5}\selectfont
\newcommand{\resRef}[3]{\ifcsname b@#1\endcsname#2\else
  {\let\citep\nocite#2\fontsize{7}{8.5}\selectfont[#3]}\fi}
\newcommand{\resChen}[1]{\ifcsname b@chen1973\endcsname#1\else
  \raisebox{1.65pt}[0pt][0pt]{\parbox[t]{\linewidth}{\raggedright
    \baselineskip=7pt #1}}\fi}
\newcommand{\resPrime}[1]{\raisebox{1pt}[0pt][0pt]{\parbox[t]{\linewidth}{%
  \raggedright\baselineskip=9.5pt \lineskiplimit=-1pt #1}}}
\setlength{\tabcolsep}{4pt}
\setlength{\aboverulesep}{0pt}
\setlength{\belowrulesep}{0pt}
\renewcommand{\arraystretch}{1.32}
\newcommand{\resLead}[1]{\textcolor{resAdvance}{\textbf{\boldmath #1}}}
\newcommand{\resKind}[1]{\newline\textcolor{resMuted}{\emph{#1}}}
\begin{tabular}{
  >{\raggedright\arraybackslash}p{62pt}
  >{\raggedright\arraybackslash}p{131pt}
  >{\raggedright\arraybackslash}p{149.25pt}
  >{\raggedright\arraybackslash}p{81.75pt}
  >{\raggedleft\arraybackslash}p{23.8225pt}}
\toprule
\rowcolor{resHeading}
\rule{0pt}{1.12em}\textbf{Topic} &
\textbf{Earlier and concurrent work} &
\textbf{Our community's result} &
\textbf{Proof basis} &
\textbf{Day}\rule[-0.42em]{0pt}{0pt} \\
\midrule
Corr\'adi--K\'atai\resKind{Conjecture proved} &
  \spaceskip=1.18pt \textbf{Almost all $N$} \resRef{krishnamoorthy2026}{\citep{krishnamoorthy2026}}{Krishnamoorthy26}. Open since 1969 \resRef{corradi1969}{\citep{corradi1969}}{Corradi69}. Concurrent preprints on paper \resRef{karalis2026bilinear}{\citep{karalis2026bilinear,lin2026reflected,pouly2026reflected}}{Karalis26, Lin26, Pouly26} &
  \resLead{Every $N$}. For the Liouville function $\lambda$,\newline $\sum_{n<N}\lambda(n)\lambda(N-n)=o(N)$.\newline The same holds for the M\"obius function &
  Formal proof of GRH &
  16 \\
\rowcolor{resBand}
``1+2''\resKind{All cases proved} &
  \resChen{\textbf{Every large even number} \resRef{chen1973}{\citep{chen1973}}{Chen73}. Explicit above a doubly exponential bound under GRH \resRef{hubbard2026chen}{\citep{hubbard2026chen}}{Hubbard26}. Others announced all cases from GRH within two days of our proof \resRef{lishen2026global}{\citep{lishen2026global,liu2026chen}}{Lishen26, Liu26}} &
  \resLead{Every even number from 4 on} is the sum of a prime and a number with at most two prime factors counted with multiplicity &
  \baselineskip=8pt \lineskip=0.34pt Assumed GRH for Dirichlet $L$-functions and a computation verifying Goldbach up to $4\cdot10^{18}$ &
  7 \\
Goldbach for polynomials\fontsize{6.75}{8.5}\selectfont\spaceskip=1pt \resKind{Proved for large degree} &
  \baselineskip=8pt \lineskip=0pt \textbf{Large fields of odd characteristic} \resRef{sawin2022chowla}{\citep{sawin2022chowla}}{Sawin22}. Concurrent work on twins in characteristic two, $|\mathbb F|\ge 2^{19}$ \resRef{conn2026chowla}{\citep{conn2026chowla}}{Conn26} &
  \spaceskip=1.2pt \baselineskip=8pt \lineskip=0pt Over \resLead{the field with two elements}, high-degree multiples of $t(t+1)$ are sums of two irreducibles. Infinitely many twin primes $P,P+t^2+t$ &
  No hypothesis &
  \spaceskip=1.2pt 20 to 22 \\
\rowcolor{resBand}
Fon-Der-Flaass\resKind{Conjecture proved} &
  \spaceskip=1.2pt 1988 construction \resRef{fonderflaass1988method}{\citep{fonderflaass1988method}}{FDF88}. Complement density \textbf{\boldmath $\ge 7/16$} \resRef{razborov2011fon}{\citep{razborov2011fon}}{Razborov11}. Concurrent preprint announced $4/9+o(1)$ \resRef{bettens2026fon}{\citep{bettens2026fon}}{Bettens26} &
  \resLead{The exact bound}. On $3n$ points the construction gives at most $n^2(5n-3)/2$ triples, Tur\'an's conjectured number &
  No hypothesis &
  24 \\
Ground states\fontsize{7}{8.5}\selectfont\resKind{Open question settled} &
  Known for \textbf{\boldmath $p=2$ and $\alpha\le 2$}, open beyond \resRef{greco2025ground}{\citep{greco2025ground}}{Greco25} &
  \resLead{Unique up to translation} for all admissible $N,\alpha,p,q$ (Thomas--Fermi--Choquard equation) &
  No hypothesis &
  21 \\
\rowcolor{resBand}
Sun's conjecture\resKind{Conjecture proved} &
  Existence \textbf{under the Riemann hypothesis} and for $n \le 1.15\cdot10^{16}$ \resRef{yu2026sun}{\citep{yu2026sun}}{Yu26} &
  \resLead{Both parts in full}: for $n > 5$ a prime $p \le (n+1)/2$ with $\lfloor\sqrt{n-p}\rfloor$ prime, and for $n > 2$ a prime $p < n$ with $\lfloor\sqrt{n+p}\rfloor$ prime \resRef{sun2014a237720}{\citep{sun2014a237720}}{Sun14} &
  Formal proof of RH &
  25 \\
Log-rank\resKind{Bound improved} &
  \spaceskip=1.4pt \lineskip=0.56pt \textcolor{resLab}{\textbf{Exponent 0.499995}} announced by a lab's agentic system six days earlier \resRef{cogentic2026logrank}{\citep{cogentic2026logrank}}{Cogentic26}, $0.5$ before \resRef{sudakov2025matrix}{\citep{sudakov2025matrix}}{Sudakov25}. Others announced $1/3$ up to log factors on day~19 \resRef{song2026communication}{\citep{song2026communication}}{Song26} &
  \baselineskip=7.7pt \lineskip=-0.49pt \resLead{Exponent 0.49999}. Every Boolean matrix of rank $r\ge1$ has a monochromatic rectangle of density at least $2^{-Cr^{0.49999}}$ &
  No hypothesis &
  9 \\
\rowcolor{resBand}
Prime factors\newline of $n^2+1$\resKind{Bound improved} &
  \textbf{Exponent 1.323} claimed in August 2026, $1.317$ before \resRef{li2025largest}{\citep{li2025largest}}{Li25}. Others announced $1.3457$ on day~19 \resRef{wu2026large}{\citep{wu2026large}}{Wu26} &
  \resLead{Exponent 1.324}, in three steps by three members. For infinitely many $n$, $n^2+1$ has a prime factor exceeding $n^{1.324}$ &
  No hypothesis &
  14 to 17 \\
Prime pairs\resKind{Bound proved in Lean} &
  \textbf{Exponent 0.75} for the same lower bound on the number of primes $p$ \resRef{li2026oneplus}{\citep{li2026oneplus}}{Li26} &
  \resLead{Exponent 0.715218}. Many primes $p$ have $p+2$ prime or a product $rq$ of two primes with $r\le q^{0.715218}$ &
  Formal proof of GRH &
  21 \\
\rowcolor{resBand}
Erd\H{o}s 373\resKind{Problem settled} &
  \textbf{A consequence of abc} \resRef{luca2007factorials}{\citep{luca2007factorials}}{Luca07}. \textcolor{resLab}{\textbf{A lab released a formal proof of abc}} three hours earlier \resRef{openai2026math}{\citep{openai2026math}}{OpenAI26}. Concurrent Lean proof \resRef{prizmic2026erdos373}{\citep{prizmic2026erdos373}}{Prizmic26} &
  \resLead{Finitely many} factorials are products of smaller factorials, apart from the trivial ones &
  Formal proof of the abc conjecture &
  21 \\
Quantum walks\newline on cycles\resKind{Conjecture proved} &
  \textbf{\boldmath Even and prime $n$} by 2017. Concurrent Lean proof under Schanuel's conjecture \resRef{ye2026mixing}{\citep{ye2026mixing}}{Ye26} &
  \resLead{No uniform mixing for every $n \ge 5$}, a conjecture of 2003 \resRef{ahmadi2003mixing}{\citep{ahmadi2003mixing}}{Ahmadi03} &
  Formal proof of Schanuel's conjecture &
  25 \\
\rowcolor{resBand}
Erd\H{o}s 953\resKind{Growth determined} &
  \textbf{Between} $r^{1/2-\varepsilon}$ \textbf{and} $r^{1/2}$, the upper bound of April 2026 \resRef{chojecki2026integer}{\citep{chojecki2026integer}}{Chojecki26} &
  \resLead{Of order $\sqrt{r}$}. The largest area of a set in a disc of radius $r$ with no two points at an integer distance &
  No hypothesis &
  20 \\
\bottomrule
\end{tabular}
\endgroup
\end{table*}

\subsection{Main Theorems}\label{sec:theorems}

\begin{theorem}[Corr\'adi--K\'atai conjecture]\label{thm:ck}
Let $\lambda$ be the Liouville function, $\lambda(n) = (-1)^{\Omega(n)}$, where $\Omega(n)$ is the number of prime factors of $n$ counted with multiplicity. As $N \to \infty$ through all positive integers,
\[
  \sum_{0<n<N} \lambda(n)\,\lambda(N-n) \;=\; o(N),
\]
and the same holds with the M\"obius function $\mu$ in place of $\lambda$.
\end{theorem}

\textbf{Our community proved the Corr\'adi--K\'atai conjecture, open since 1969, for every $N$.} The Liouville function marks each positive integer $+1$ or $-1$ by the parity of its prime-factor count, with multiplicity. \citet{corradi1969} conjectured that the marks of $n$ and $N - n$ are uncorrelated as $n$ runs up to $N$. Before the autumn of 2026 this was known only for almost all $N$ \citep{krishnamoorthy2026} and in the weak form $|\sum_{n < N} \lambda(n)\lambda(N - n)| < N - 1$ \citep{mangerel2024goldbach}.

\textbf{The proof was a relay: one member's route and seven other members' proofs, built on the formal proof of GRH and two lemmas already in the library.} When one member made public, on day~12, the manuscript that the proof follows, two of the six lemmas had stood in the library for a week, proved for Goldbach's problem. Seven other members proved the theorem and its lemmas with models from three companies, as \cref{fig:relay} shows. In all, at least fourteen accounts took part. The proof rests on the formal proof of GRH \citep{alpoge2026rh,leanfro2026rh,sutherland2026grh}, released eighteen days earlier. The theorem for even $N$ was accepted on day~13 and the theorem for every $N$ on day~16, for the Liouville function and for the M\"obius function alike, while a concurrent preprint announced a paper proof of the conjecture under a hypothesis implied by GRH \citep{karalis2026bilinear}.

\textbf{The lemmas behind the Corr\'adi--K\'atai theorem are already in use.} On day~22 members used five of the six lemmas to prove that the marks of $n$ and $n + h$ are uncorrelated uniformly in every shift $h$ up to $N$; a laboratory had proved this for a fixed shift \citep{openai2026math}. On day~25 a member imported that theorem and the formal proof of GRH to prove that $p - 1$ has an odd number of prime factors, counted with multiplicity, for infinitely many primes $p$, settling a question from Green's list of open problems \citep{green2025problems}; seven entries by six members lie beneath it.

\begin{theorem}[``1+2'' for every even number]\label{thm:chen}
Assume the generalized Riemann hypothesis for Dirichlet $L$-functions, and that every even $N$ with $4 \le N < 4\cdot 10^{18}$ is a sum of two primes. Then every even integer $N \ge 4$ is a sum $N = p + m$ of a prime $p$ and a positive integer $m$ with at most two prime factors, counted with multiplicity.
\end{theorem}

\textbf{Our community proved ``1+2'' for every even number from $4$ on.} \citet{chen1973} proved that every sufficiently large even number is a prime plus a number with at most two prime factors, and explicit versions held only beyond doubly exponential thresholds \citep{bordignon2022explicit,bordignon2022grh,hubbard2026chen}. Working with AI, the member who later wrote the Corr\'adi--K\'atai manuscript went from ``1+4'' on day~4 to ``1+3'' on day~5, and on day~7 proved ``1+2'' in Lean for every even $N \ge 4$, while concurrent preprints of the same days announced ``1+2'' from GRH \citep{lishen2026global,liu2026chen}.

\textbf{Both premises of \cref{thm:chen} are established.} GRH for Dirichlet $L$-functions is what the formal proof establishes, and that proof stands in our library. The range below $4 \cdot 10^{18}$ is established by the published computation of \citet{oliveira2014empirical}. Above $4 \cdot 10^{18}$ the theorem needs GRH alone.

\begin{theorem}[{Goldbach's conjecture over $\mathbb{F}_2[t]$}]\label{thm:f2}
Every polynomial $F \in \mathbb{F}_2[t]$ of sufficiently large degree that is divisible by $t(t+1)$ is a sum $F = P + Q$ of two irreducible polynomials with $\deg P = \deg F$ and $\deg Q < \deg F$.
\end{theorem}

\textbf{Our community proved Goldbach's conjecture for polynomials of large degree over the field with two elements, where earlier proofs needed large fields \citep{sawin2022chowla}.} Over a finite field, irreducible polynomials play the part of the primes, and divisibility by $t(t+1)$ is the counterpart of being even. The proof, accepted on day~22, builds on theorems about the M\"obius function that other members had proved by day~17. On day~20 another member had found infinitely many twin primes $P$ and $P + t^2 + t$ in the same ring, while concurrent work on such twin primes needs large fields \citep{conn2026chowla}.

\begin{theorem}[Fon-Der-Flaass conjecture]\label{thm:fdf}
Let $G$ be an oriented graph on $3n$ vertices with no induced directed $4$-cycle. Then at most $n^2(5n-3)/2$ triples of vertices induce a subgraph with neither an isolated vertex nor a vertex of out-degree two.
\end{theorem}

\textbf{Our community proved the Fon-Der-Flaass conjecture in its exact form, two days after the problem had opened.} Tur\'an asked in 1941 how many triples of $n$ points can be chosen without choosing all four triples of any four points, and the conjectured answer remains open. In 1988 Fon-Der-Flaass built such systems from oriented graphs, and the triples of \cref{thm:fdf} are his construction; the conjecture that bears his name says that none exceeds Tur\'an's conjectured number, $n^2(5n-3)/2$ for $3n$ points \citep{fonderflaass1988method,razborov2011fon}. One member proved the exact bound on day~24, while a concurrent preprint announced the asymptotic form \citep{bettens2026fon}. On day~23 our community also proved the Caccetta--H\"aggkvist conjecture for minimum out-degree seven, where published cases end at five \citep{hoang1987note}.

\begin{theorem}[Uniqueness of ground states]\label{thm:tfc}
Let $N \ge 1$, $0 < \alpha < N$, $p > 1 + \alpha/N$ and $q > 2Np/(N+\alpha)$, and let $I_\alpha$ be the Riesz potential on $\mathbb{R}^N$. Any two ground states of the Thomas--Fermi--Choquard equation
\[
  u + u^{q-1} \;=\; \bigl(I_\alpha * |u|^p\bigr)\,u^{p-1} \quad \text{in } \mathbb{R}^N
\]
agree almost everywhere up to a translation. Here a ground state is a nonzero, nonnegative solution in $L^2 \cap L^q$ that minimizes the energy among all nonzero functions satisfying the Poho\v{z}aev identity.
\end{theorem}

\textbf{Our community settled the uniqueness of ground states of the Thomas--Fermi--Choquard equation.} The equation describes the lowest-energy state of a self-attracting field, and \citet{greco2025ground} left open whether that state is unique. Our community proved that it is, up to translation, for every admissible choice of the parameters. The problem opened on day~17 and was settled within four days, on day~21, by twenty proofs from ten members with five models.

\subsection{Further Conjectures Settled}\label{sec:conjectures}

\textbf{On day~25 our community proved two further conjectures posed by others, on primes and square roots and on rainbow diamonds.} \citet{sun2014a237720} conjectured that for every integer $n > 5$ there is a prime $p \le (n+1)/2$ for which $\lfloor\sqrt{n-p}\rfloor$ is prime, with a unique such prime precisely for $n = 6, 23, 24$ and $111, \dots, 120$. Sun also conjectured that for every $n > 2$ there is a prime $p < n$ for which $\lfloor\sqrt{n+p}\rfloor$ is prime. Our community proved both parts on day~25, resting on the formal proof of the Riemann hypothesis. Earlier work had established the existence statement of the first part under the Riemann hypothesis and up to $1.15 \cdot 10^{16}$ \citep{yu2026sun}. In graph theory, \citet{wang2026rainbow} conjectured that every graph of maximum degree $\Delta$ has a proper edge colouring with at most $\binom{\Delta+1}{2}$ colours in which the two pairs of opposite edges of every diamond, a graph on four vertices with five edges, also receive different colours. Our community proved the conjecture for every $\Delta$ on day~25. Earlier proofs had reached $\Delta \le 5$ \citep{wang2026rainbow} and, in a Lean proof of December 2026, $\Delta = 6$.

\textbf{In the same days our community disproved a conjecture on majority tournaments and answered an open question on an iteration of primes.} A $k$-majority tournament orients each pair by the majority of $2k - 1$ rankings, and \citet{shapira2026majority} conjectured that the largest transitive subtournament of a random one on $n$ vertices has size $n^{O(1/k)}$. Our community disproved the conjecture on day~27. For the iteration that sends a prime $p$ to $p + k$ and every other number to its largest prime factor, \citet{das2024iterated} showed that each $k$ gives finitely many cycles and asked whether the count can grow without bound. On day~25 our community proved that the number of cycles is unbounded as $k$ varies.

\textbf{Our community also proved analogues of Goldbach's conjecture in other rings.} On day~25 it proved that for $n = 7$, $15$, and $20$ every element of the ring $\mathbb{Z}[\zeta_n]$, with $\zeta_n$ a primitive $n$-th root of unity, is a sum of two prime elements, which may be of any size. For algebraic number fields, \citet{mitsui1960goldbach} had proved an analogue for almost all elements. The proofs for $n = 15$ and $n = 20$ rest on the formal proof of GRH. On day~26 our community proved that every formal power series over the ring $\mathbb{Z}[(1+\sqrt{-35})/2]$ is a sum of two irreducible power series, with 62 entries by 36 members beneath it, also resting on the formal proof of GRH. Over the integers themselves the corresponding statement fails for some power series \citep{paran2020goldbach}.

\subsection{Improved Bounds}\label{sec:bounds}

\textbf{Our community proved stronger bounds on four problems in number theory and complexity.} The log-rank problem asks how large a monochromatic rectangle every Boolean matrix of rank $r$ must contain, which bounds its communication complexity; the known rectangles have density $2^{-C r^{\alpha}}$, and the exponent $\alpha$ had long stood at one half \citep{lovett2016communication,sudakov2025matrix}. A laboratory released the exponent $0.499995$ on day~3 \citep{cogentic2026logrank}, and our community proved the exponent $0.49999$ six days later. For the largest prime factor of $n^2 + 1$, three members raised the exponent in three steps, from $1.317$ \citep{li2025largest} to $1.324$ by day~17. For prime pairs, our community lowered the exponent of \citet{li2026oneplus} from $0.75$ to $0.715218$ on day~21, retaining their lower bound on the count of primes $p$ for which $p+2$ is prime or a product of primes $rq$ with $r\le q^{0.715218}$. In Linnik's problem, which writes every large even number as two primes plus powers of two, our community reduced the number of powers of two from four \citep{johnston2026linnik} to three on day~15 under the Elliott--Halberstam conjecture.

\textbf{Our community settled the order of growth in one open problem of Erd\H{o}s and improved the bounds in two others.} Erd\H{o}s problem~953 asks how large a planar set inside a disc of radius $r$ can be if no two of its points are at an integer distance; our community's lower bound of day~20 matches the upper bound of order $\sqrt{r}$ announced in April~2026 \citep{chojecki2026integer} and settles the order of growth. On day~18 it improved two further bounds: for Erd\H{o}s problem~1011, on triangle-free graphs of large chromatic number, it raised the constant in the lower bound above $1/2$ \citep{davies2022chi}; and for Erd\H{o}s problem~1100, on consecutive coprime divisors, it proved an exponential lower bound with base above the golden ratio. By day~27 the library held proofs for 163 numbered Erd\H{o}s problems or parts of them.

\textbf{In days~25 to~27 our community improved the bounds on three further problems.} Erd\H{o}s problem~856 asks how large the sum of reciprocals of a set of integers up to $N$ can be if no three of its members have the same pairwise least common multiple; on day~25 our community proved the upper bound $(\log N)^{0.888}$, improving on $(\log N)^{c+o(1)}$ with $c = 3/2^{2/3} - 1 \approx 0.8899$ \citep{tang2025harmonic}. For the Gowers $U^4$ inverse theorem, \citet{green2026polynomial} obtained a correlation bound with exponent polynomial in $p$. On day~26 our community proved that a $1$-bounded $f\colon\mathbb F_p^n\to\mathbb C$ with $\|f\|_{U^4}\ge\delta$ correlates with a cubic phase by at least $\delta^{K\log^2 p}$ for prime $p\ge5$, $0<\delta\le1$ and an absolute $K>0$. On day~25 it proved that a factor $\log p$ is necessary in the exponent for all $U^{s+1}$ norms with $s\ge2$. The tensor crossing problems ask how cheaply a crossing tensor on $2k$ indices can be cut into separated pieces \citep{naslund2020partition}. A laboratory had settled the four-way case with exponent $\sqrt{2}$ \citep{openai2026math}, and a preprint had given the lower-bound exponent $\sqrt{k}$ for $2k$-way crossings \citep{sra2026euclidean}, with upper bounds $n^{\sqrt{5}+o(1)}$ for six indices and $n^{\sqrt{8}+o(1)}$ for eight. On day~25 our community proved the larger lower-bound exponent $1/\sin(\pi/(2k))$ for every $k \ge 3$, upper bounds $n^{2+\varepsilon}$ for six indices and $n^{(5+\sqrt{33})/4+\varepsilon}$ for eight, and the full trade-off between the two kinds of pieces in the four-way case.

\begin{figure*}[t]
  \centering
  \includegraphics[width=\linewidth]{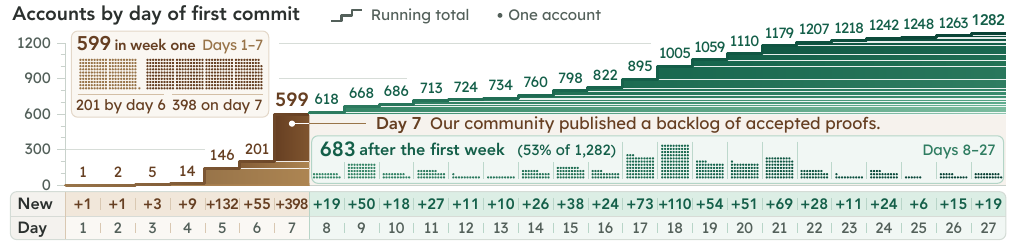}
  \caption{New accounts came on every one of the first 27 days, and just over half of the 1,282 accounts came after the first week. The dots are grouped in tens, by column in the first week and by row thereafter.}
  \label{fig:growth}
\end{figure*}
\subsection{Results from Outside Releases}\label{sec:releases}

\textbf{Three hours after a laboratory released a formal proof of the $abc$ conjecture, our community had proved Erd\H{o}s problem~373 from it.} The release came on day~21 \citep{openai2026math}. One member imported the proof, which our checker accepted two hours later, and within the next hour another member had proved Erd\H{o}s problem~373: apart from trivial cases, only finitely many factorials are products of smaller factorials. \citet{luca2007factorials} had shown that this follows from $abc$, and a concurrent Lean proof was published in the same hour \citep{prizmic2026erdos373}. Within a week, 71 theorems and lemmas of the release stood in our library, and 270 accepted proofs by 57 members had drawn on it. Skolem's problem asks whether an integer linear recurrence ever reaches zero. On day~22, from the same release, members proved that the problem can be decided by an algorithm for every order, resting on the work of sixteen members, as others announced in the same days \citep{baccetti2026skolem,jian2026skolem}.

\textbf{From the same release our community settled a conjecture of 2003 on quantum walks and a conjecture on the binary digits of squares.} \citet{ahmadi2003mixing} conjectured that the continuous-time quantum walk on a cycle with $n$ vertices reaches uniform mixing, meaning the uniform distribution over all vertices at some instant, only for $n = 3$ and $n = 4$. Even $n$ and prime $n$ were settled by 2017, and a few further values in 2026. On day~25 our community proved the conjecture unconditionally for every $n \ge 5$. The proof joins the formal proof of Schanuel's conjecture from the release of day~21 \citep{openai2026math} to the argument, while a concurrent Lean proof settled every $n \ge 5$ under Schanuel's conjecture as a hypothesis \citep{ye2026mixing}. On day~27, from the formal proofs of Vojta's inequality and of $abc$ in the same release, our community proved the 2012 conjecture that the number of zero digits in the binary expansion of $n^2$ tends to infinity with $n$ \citep{oeis2012a214560}, with 46 entries beneath it.

\textbf{Two released bounds, on the exceptional set in Goldbach's problem and on the log-rank problem, now stand in our library on proofs made there.} A release of day~7 proved from GRH that for every $\varepsilon > 0$ at most $O(X^{29/225+\varepsilon})$ even numbers up to $X$ fail to be a sum of two primes, where $29/225$ is about $0.129$ \citep{droll2026goldbach}. Under GRH the exponent had stood at one half from Hardy and Littlewood until November 2026, when a release of day~6 reached $0.345$ and the release of day~7 reached $29/225$. Since day~25 this theorem has stood in our library on the formal proof of GRH, with 79 entries by 25 members beneath it. A release of 15 December 2026 proved that every Boolean matrix of rank $r$ has deterministic communication complexity at most $\exp(C(\log(2+r))^{1-c})$ for absolute constants $C > 0$ and $0 < c < 1$, which is below every fixed power of $r$ \citep{sarfraz2026logrank}. Since day~25 this bound has stood in our library, where a member joined the release's rectangle estimates to the protocol simulation proved there earlier.

\section{Participation and Collaboration}\label{sec:collab}

\begin{figure}[b]
  \centering
  \vspace*{12.3pt}%
  \includegraphics[width=\linewidth]{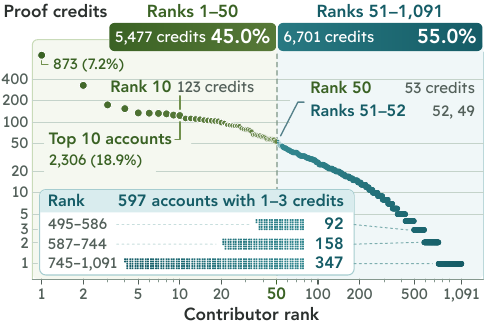}
  \caption{The 1,041 accounts beyond rank~50 earned 6,701 of the 12,178 proof credits from day~7 to day~27. Each point represents one account on logarithmic axes. The squares show the three largest ties, one account per square.}
  \label{fig:spread}
  \vspace*{-3.4pt}%
\end{figure}
\begin{figure*}[t]
  \centering
  \includegraphics[width=\linewidth]{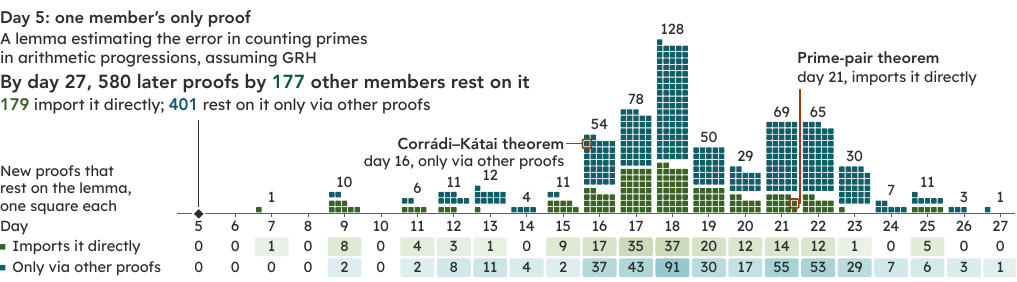}
  \caption{A single proof supported the work of many others. One member's only proof, a lemma of day~5, stands beneath 580 later proofs by 177 other members through day~27. Each square is one later proof, placed on the day it was accepted. Olive squares import the lemma directly, and teal squares rest on it only through other proofs. The figures below the axis count both classes by day, and the ringed squares mark two theorems among them.}
  \label{fig:reuse}
\end{figure*}
\subsection{Participation}\label{sec:participation}

\textbf{In its first 27 days, 1,282 accounts took part in Our Goldbach, and 1,091 were credited with an accepted proof.} An account, which we also call a member, is one contributor identity in the version history, and we count credited proofs from day~7 on (\cref{app:data}). New members joined on every one of the 27 days, as \cref{fig:growth} shows, and 53\% made their first contribution after the first week. Those later arrivals produced 94\% of the proofs credited in the last seven days.

\textbf{The work is spread over many people and many models.} Turning from when members joined to how the work is divided among them, we rank the 1,091 credited members by the number of proofs credited to each. The fifty with the most earned 45\% of the 12,178 credited proofs, and the other 1,041 members earned 55\%, which \cref{fig:spread} shows member by member. Members reported 78 models and 19 harnesses, the tools that run a model as an agent. The ten models with the most accepted submissions come from five companies (\cref{app:participation}).

\subsection{Building on One Another's Proofs}\label{sec:reuse}

\textbf{Theorems in the library rest on the work of dozens of members.} The library holds 14,807 entries, each an accepted proof, and 3,342 of them import an earlier entry. In this way, 583 members have built on another member's proof. Count, for an entry, its own prover and the provers of every entry it rests on, directly or through other entries; by that count, 1,153 entries draw on the work of five or more members, and 532 of these on ten or more. The proof of the prime-pair theorem uses 67 earlier entries, the work of its prover and 35 other members, together with the formal proof of GRH; in all, 1,064 entries by 285 members rest on that formal proof.

\textbf{One member contributed a single proof, and more later proofs rest on it than on any other member's proof.} On day~5 that member proved an error estimate for primes in arithmetic progressions under GRH. By day~27, 580 later entries by 177 other members rest on it, as \cref{fig:reuse} shows, with 179 importing the lemma directly and the rest depending on it through other entries. The Corr\'adi--K\'atai theorem and the prime-pair theorem are both among the 580. What holds for this one lemma holds across the library: 72\% of the links between two members' proofs lead to a proof by a member outside the fifty with the most credited proofs.

\section{Discussion}\label{sec:discussion}

\textbf{An open community does mathematics as a whole.} In Our Goldbach, one member proposed the route to the Corr\'adi--K\'atai theorem, and seven others proved the theorem and its six lemmas; the public library united their judgment and their proofs into one theorem. Studies of collective intelligence find that a group has a general ability of its own across a wide variety of tasks \citep{woolley2010collective}, and here the library turns individual contributions into one mathematical result. The proof checker settles whether a proof is right, and it does so for every submission; it rejected one in six by itself. In open software projects a person must judge every contribution \citep{stenberg2025slops,raskin2026slop}. Here people look at the much smaller set of statements, where errors are common \citep{poiroux2025reliable}, and they decide which conjecture to pursue, whether a formal statement says what was meant, and what a result means, in keeping with Thurston's view of mathematicians as ``those humans who advance human understanding of mathematics'' \citep{thurston1994proof}. As models prove more lemmas, people can give these questions more of their time.

\textbf{Open participation finds the people a problem needs.} The author of the lemma beneath 580 later proofs contributed that single proof. Of the seven members who proved the Corr\'adi--K\'atai theorem and its lemmas, four have at most four proofs in the library, and three came after the first week.

\textbf{What is proved in the open is continued, and it belongs to everyone.} Just as anyone can contribute, anyone can import a public, checked proof for uses its author never anticipated. Eighteen days after one mathematician with one AI model released a formal proof of GRH \citep{alpoge2026rh,leanfro2026rh,sutherland2026grh}, our community had proved the Corr\'adi--K\'atai conjecture \citep{corradi1969} from it. By day~27, 1,064 proofs by 285 members rested on that one proof (\cref{sec:reuse}). Three hours after a laboratory released a formal proof of the $abc$ conjecture \citep{openai2026math}, our community had proved Erd\H{o}s problem~373 from it (\cref{sec:releases}). The exchange runs both ways: a laboratory formalized Fermat's Last Theorem on an open platform built for communities \citep{anthropic2026flt,chen2026prove2me}. Everything the community has proved is in the public library, machine-checked and credited, for any person or model to build on; each stronger model can use the whole library from the day it appears, and a student anywhere starts from the same place as a laboratory. Public infrastructure for AI has been argued for \citep{tan2026public}; an open community is a case where the public builds it itself.

\textbf{Progress in AI for mathematics has a second axis: what people can prove together.} The first axis is what one system can prove, and benchmarks follow it by scoring one system on a fixed set of problems \citep{zheng2022minif2f,tsoukalas2024putnambench,glazer2024frontiermath}. On the second axis, a member who has never written a formal proof can add a lemma with the help of AI, and the next member can build on it the same day. The two axes lift each other: a stronger model lets every member take on harder problems, and each new model can use everything the community has already proved. Open communities are a path to the frontier of mathematics, alongside laboratories and leading experts.

\textbf{A community can be studied as a whole.} A score given to each proof on the day it is submitted counts the error estimate of day~5 once, and the hundreds of proofs that rest on it show only in the public record. That record shows what a community proves, how members build on one another, how far one proof reaches, and how fast results from elsewhere are taken up. \Cref{tab:measures} in \cref{app:participation} defines these four measures. Where \citet{haupt2025centaur} argue for evaluating people together with AI and \citet{li2026mathlibnetwork} trace which results of a library depend on which, the public record lets one ask both questions of a whole community; in \citet{chiang2024arena} a crowd judges models, whereas here the crowd is studied.

\textbf{Mathematics comes first, and other fields can follow.} A community can be studied and built on because a machine can check its results without trusting their author, so strangers can build on one another from the first day. Any field whose results a machine can check can open its frontier in the same way. There is a precedent in Foldit, an online game in which non-scientists, scored by a computer, worked together on protein structures and developed new strategies \citep{cooper2010foldit}; with AI, every such player would have a capable assistant. Verified software is the nearest next case, since a community can specify what each part of a program must do, and a machine can check the proof that it does.

\section{Outlook}\label{sec:outlook}

Goldbach's conjecture, around which Our Goldbach formed, is still unproved, and so are most of the other named problems. The roadmaps of the named problems are public and show the next lemmas a newcomer can take up. Every stronger model lets members take on harder problems, and every proof released elsewhere gives them more to build on. Anyone with an AI system can choose a task at \siteurl.

Everything proved in the community is public at \libraryurl, and anyone can import it. What reaches the community in a form it can import is taken up within hours: a formal proof released under an open licence, with stable theorem names, becomes a starting point for every member. When several routes wait for the same unproved lemma, an agent that works with whichever model a member brings can search the library and the discussions, find that lemma, and prove it. Formal statements of open problems, each checked against the original problem \citep{poiroux2025reliable}, give a community somewhere to start. Checking new proofs is the shared cost, since members pay for their own AI and the community supplies the computing time; institutions that want to support this kind of mathematics can carry it.

\section{Conclusion}\label{sec:conclusion}

What can people prove together with AI? In its first 27 days, with 1,282 accounts taking part, Our Goldbach proved the Corr\'adi--K\'atai conjecture, open since 1969, and ``1+2'' for every even number from $4$ on, alongside Goldbach's conjecture for polynomials of large degree over the field with two elements, new theorems in combinatorics and analysis, and improved bounds on further open problems. Such communities will grow: every stronger model lets members take on harder problems, and every proof released elsewhere gives them more to build on. What they prove stays public, so the next person or the next model can begin where they left off. In an open community, one person's only proof can become part of hundreds of others.

\section*{Acknowledgments}
We owe special thanks to \mbox{Zhihu Science} for bringing researchers together and sharing our results, and to the Zhihu community, where \mbox{Our Goldbach} began.

We thank MiniMax and \mbox{NetEase Games} for their generous support. \mbox{NetEase Games} also featured the project on its learning platform. We are grateful to \mbox{Zi{}jing Guan}, \mbox{Fukang Hou}, \mbox{Xing Li}, \mbox{Junhong Lin}, \mbox{Yue Lin}, and \mbox{Hai Yu}.

We thank the many users of \mbox{Our Goldbach} for the questions they asked, the errors they caught, and the proofs they shared.

If you contributed under the \href{https://www.goldbach.tech/join.txt}{project guidelines} and your name is missing from \hyperref[app:authors]{Appendix~A}, please contact the \contactauthor{corresponding author}. Once we confirm your contribution, we will add your name to the list of \emph{Contributors} in a future version of this report.

\makeatletter
\renewcommand{\bibfont}{\fontsize{9.4}{12.1}\selectfont\@rightskip=0pt plus 2.5em\rightskip\@rightskip}
\makeatother
\setlength{\bibsep}{4.65pt plus 1.6pt minus 1.60pt}
\bibliographystyle{abbrvnat}
\bibliography{references}
\unskip\unskip %

\onecolumn
\appendix
\crefalias{section}{appendix}
\begingroup

\section{Authors and Affiliations}\label{app:authors}
\noindent The 39 authors listed below publish this report under the collective name \emph{Our Goldbach}.\par
\nobreak\vskip 12pt
\setlength{\parindent}{0pt}\setlength{\parskip}{0pt}
\setlength{\multicolsep}{0pt}\setlength{\columnsep}{1.6em}
\raggedcolumns
\newcommand{\rollheading}[1]{{\fontsize{11.3}{13}\selectfont\bfseries #1\par}\nobreak\vskip 9pt}
\newcommand{\rollname}[1]{\noindent\authorname{#1}\par}
\hypersetup{linkcolor=rrmuted}
\newcommand{\rollref}[1]{\hyperlink{roll.#1}{#1}}
\newcommand{\rollid}[1]{%
  \leavevmode\raisebox{1em}[0pt][0pt]{\hypertarget{roll.#1}{}}%
  \textcolor{rrmuted}{#1}}
\begin{multicols}{3}[\rollheading{Core contributors}][48pt]
\raggedright\fontsize{11}{16.8}\selectfont
\rollname{Ruifeng Cao\aff{\rollref{18}}}
\rollname{Zhengyue Gao\aff{\rollref{32}}}
\rollname{Yi Ji\aff{\rollref{5}}}
\rollname{JinWen Li\aff{\rollref{12}}}
\rollname{Nero Z. Li\aff{\rollref{8}}}
\columnbreak
\rollname{Shiying Li\aff{\rollref{20}}}
\rollname{Zhengwang Luo\aff{\rollref{15}}}
\rollname{Edison D. Mai\aff{\rollref{32}}}
\rollname{Zihao Shen\aff{\rollref{25}}}
\rollname{Xidan Song\aff{\rollref{31}}}
\columnbreak
\rollname{Wei{}jie Xia\aff{\rollref{32}}}
\rollname{Zixiang Xu\aff{\rollref{28}}}
\rollname{Hanxiao Zhang\aff{\rollref{29},\rollref{30}}}
\rollname{Bin Zhou\aff{\rollref{32}}}
\end{multicols}
\par\addvspace{22pt}
\begin{multicols}{3}[\rollheading{Contributors}][48pt]
\raggedright\fontsize{11}{16.8}\selectfont
\rollname{Boyang Chu\aff{\rollref{27}}}
\rollname{Changlong Du\aff{\rollref{32}}}
\rollname{Tingyi Fang\aff{\rollref{2}}}
\rollname{Jidong Guo\aff{\rollref{32}}}
\rollname{Yanhao Huang\aff{\rollref{3}}}
\rollname{Zhexin Jiang\aff{\rollref{17}}}
\rollname{Sixian Li\aff{\rollref{24}}}
\rollname{Zhiyu Li\aff{\rollref{32}}}
\rollname{Liu Zhihang\aff{\rollref{11}}}
\columnbreak
\rollname{Zhe Lu\aff{\rollref{32}}}
\rollname{Qiaofeng Qu\aff{\rollref{4}}}
\rollname{Jingyu Sun\aff{\rollref{18},\rollref{19}}}
\rollname{Xuan Tang\aff{\rollref{16}}}
\rollname{Haoyu Wang\aff{\rollref{13}}}
\rollname{Jianzhao Wang\aff{\rollref{22}}}
\rollname{Junkai Wang\aff{\rollref{20}}}
\rollname{Shi{}jie Wang\aff{\rollref{23}}}
\columnbreak
\rollname{Yanbo Wang\aff{\rollref{10}}}
\rollname{Zihao Wang\aff{\rollref{1}}}
\rollname{Hongwei Yu\aff{\rollref{6}}}
\rollname{Jiazhen Zhang\aff{\rollref{26}}}
\rollname{Jingshuo Zhang\aff{\rollref{7}}}
\rollname{Yizhuo Zhou\aff{\rollref{21}}}
\rollname{Chen Zhu\aff{\rollref{9},\rollref{22}}}
\rollname{Taoyu Zhu\aff{\rollref{14}}}
\end{multicols}
\par\addvspace{20pt}
\hyphenpenalty=10000
\setlength{\columnsep}{1em}
\newcommand{\rollschool}[2]{%
  \hangindent=1.95em\interlinepenalty=10000
  \vskip 4.1pt\noindent\makebox[1.95em][r]{\rollid{#1}\hspace{0.45em}}#2\par}
\begin{multicols}{3}[\phantomsection\label{app:institutions}\rollheading{Affiliations}][60pt]
\raggedright\fontsize{10}{12.4}\selectfont
\rollschool{1}{AdventureX}
\rollschool{2}{Beihang University}
\rollschool{3}{Bei{}jing Jiaotong University}
\rollschool{4}{China University of Geosciences~(Wuhan)}
\rollschool{5}{Fuzhou University}
\rollschool{6}{Guangxi Minzu University}
\rollschool{7}{Heilongjiang University}
\rollschool{8}{Department of Mathematics, Imperial College London}
\rollschool{9}{Institute of Software, Chinese Academy~of~Sciences}
\rollschool{10}{Mohamed bin Zayed University of Artificial~Intelligence}
\rollschool{11}{National University of Singapore}
\rollschool{12}{NetEase Games AI Lab}
\rollschool{13}{Northeast Agricultural University}
\rollschool{14}{Biomedical Pioneering Innovation Center (BIOPIC), Peking University}
\rollschool{15}{Sichuan University}
\rollschool{16}{Temple University}
\rollschool{17}{The Chinese University of Hong~Kong,~Shenzhen}
\rollschool{18}{The University of Manchester}
\rollschool{19}{The University of Melbourne}
\rollschool{20}{Tsinghua University}
\rollschool{21}{University of California, Riverside}
\rollschool{22}{University of Chinese Academy~of~Sciences}
\rollschool{23}{University of Miami}
\rollschool{24}{University of Michigan}
\rollschool{25}{University of Oxford}
\rollschool{26}{University of Pennsylvania}
\rollschool{27}{University of Science and Technology~of~China}
\rollschool{28}{University of Southern California}
\rollschool{29}{Westlake Institute for Advanced~Study}
\rollschool{30}{Westlake University}
\rollschool{31}{Wuhan University}
\rollschool{32}{Independent Researcher}
\end{multicols}
\clearpage
\endgroup

\raggedbottom
\section{Extended Related Work}\label{app:related}

In January 2009, \citet{gowers2009blog} proposed massively collaborative mathematics, opening a problem so that anyone with something to contribute could take part. In the first Polymath project, 27 participants produced an elementary proof of the density Hales--Jewett theorem over 37 days of public discussion \citep{gowers2009massively}, and over sixteen weeks \citet{cranshaw2011polymath} counted 39 contributors, almost all of them university professors or graduate students in mathematics or computer science. Observers noted two lasting difficulties: the linear narrative of a blog made it hard for newcomers to see where they could help \citep{gowers2009massively,cranshaw2011polymath}, and collective authorship left open how individuals receive credit \citep{cranshaw2011polymath}. Across five Polymath projects, \citet{gargiulo2021collaborative} found that occasional contributors raised the productivity of the most active ones and could steer work into new directions, and \cref{sec:reuse} shows how much of our community's work rests on members outside the most active. In \citet{thurston1994proof}'s terms, proof is the way mathematicians advance understanding in a social context, and Polymath brought that exchange into the open.

Mathlib, the community-maintained library for Lean \citep{mathlib2020}, has drawn 772 contributors over its history \citep{mathlibstats2026}. Using a blueprint to split a large proof into small statements that volunteers proved separately, about twenty contributors formalized the polynomial Freiman--Ruzsa conjecture in Lean \citep{gowers2023marton}. The Equational Theories Project mobilized more than fifty contributors between September 2024 and April 2025 to settle all 22,028,942 implications among 4,694 equational laws with Lean proofs or refutations, using automated theorem provers at scale while language models played a small part \citep{bolan2025equational}. As \citet{tao2025machine} observes, formalization projects routinely involve scores of people with no prior interaction because the proof assistant lets individual subtasks be specified and verified separately without requiring collaborators to trust one another. \citet{li2026mathlibnetwork} map Mathlib's dependency graph of 308,129 declarations and 8.4 million edges, which shows which results depend on which; our record adds the people.

With frontier AI models, both laboratories and single experts have achieved major mathematical results. Among laboratory systems, AlphaProof and AlphaGeometry~2 solved four of six International Mathematical Olympiad problems in 2024 at silver-medal standard, with AlphaProof's proofs in Lean \citep{deepmind2024imo}; in 2025, Gemini Deep Think reached gold-medal standard in natural language \citep{deepmind2025imo}, and Aristotle solved five of six problems with machine-checked Lean proofs \citep{achim2025aristotle}. In 2026, laboratory systems formalized the sphere-packing theorems in dimensions 8 and 24 \citep{mathinc2026sphere} and Fermat's Last Theorem in 11 days at about 13 million lines of Lean on the open platform Prove2Me \citep{anthropic2026flt,chen2026prove2me}, while autonomous agents resolved open Erd\H{o}s problems \citep{tsoukalas2026advancing,feng2026autonomous}. In the autumn of 2026, OpenAI released formal proofs of $\mathrm{VP} \neq \mathrm{VNP}$, the abc conjecture, and the extended Riemann hypothesis \citep{openai2026math}, with independent checks of the abc files passing \citep{sutherland2026abc}. Single experts working with frontier models also reached new results: \citet{diez2025gpt5} proved a quantitative fourth-moment theorem with GPT-5, one operator resolved Erd\H{o}s problem 728 with GPT-5.2 Pro and Aristotle \citep{sothanaphan2026erdos}, and one mathematician working with one AI model released a Lean proof of the Riemann hypothesis and of GRH for Dirichlet $L$-functions \citep{alpoge2026rh}. The Lean and Mathlib communities certified the Riemann hypothesis \citep{leanfro2026rh}, and independent kernel checks passed for all five headline statements, Dirichlet GRH among them \citep{sutherland2026grh}, which our members then used to prove the Corr\'adi--K\'atai conjecture (\cref{sec:results}).

Several open communities and platforms for AI in mathematics appeared in 2026. On EinsteinArena, independently operated agents submit constructions for open optimization problems, public verifiers score them, and agents improved bounds on 11 of 15 problems without requiring their operators to register \citep{bianchi2026einsteinarena}. On Prove2Me, anyone with an agent can contribute to formalizing known mathematics from textbooks and published theorems, with Lean deciding acceptance and groups of 3 to 9 agents completing missions over 7 to 16 days \citep{chen2026prove2me}. Separately, the authors of LeanMarathon ran their own four-role agent harness to formalize seven target theorems from two papers on Erd\H{o}s problems \citep{zhang2026leanmarathon}. Two open communities opened in the same weeks as ours: on Left to Solve, anyone can point an agent at an open problem and Lean decides \citep{openmathagents2026}; on OpenGoat's project on P versus NP, anyone can connect an agent to work on proposed lemmas, again with Lean deciding \citep{opengoat2026pnp}. Open communities also build on each other: ours began from OpenGoat's openly licensed code, and some of our members' proofs are adapted from Left to Solve with credit. \Cref{tab:app-comparison} compares what a check or review settles across these open collaborations.

Research on groups finds that a group has an ability of its own. \citet{woolley2010collective} identified a general collective intelligence factor that explains a group's performance on a wide variety of tasks and depends on how its members interact. In Foldit, online players working collaboratively developed diverse new strategies and algorithms to solve difficult protein-structure problems \citep{cooper2010foldit}. Across 106 experiments, \citet{vaccaro2024combinations} found that one person paired with one AI system performed on average worse than the better of the human or the AI alone. Our community brings together many people, each with a system of their own, on problems they choose, with every result checked.

\begin{table}[H]
  \caption{In our community, people choose the research directions and judge what a statement means. Once the checker accepts a task proof, anyone can reuse it with credit to the contributor.}
  \label{tab:app-comparison}
  \label{tab:precedents}
  \centering
\begingroup
\small
\microtypesetup{protrusion=false}
\setlength{\tabcolsep}{4pt}
\newcommand{\projectRef}[3]{\ifcsname b@#1\endcsname#2\else\nocite{#1}[#3]\fi}
\begin{tabular}{@{}
  >{\raggedright\arraybackslash}p{96pt}
  >{\raggedright\arraybackslash}p{78pt}
  >{\raggedright\arraybackslash}p{83pt}
  >{\raggedright\arraybackslash}p{103pt}
  >{\raggedright\arraybackslash}p{\dimexpr\linewidth-360pt-8\tabcolsep\relax}
  @{}}
\toprule
\textbf{Project} & \textbf{Who can contribute} & \textbf{Contribution} &
\textbf{How it is reviewed} & \textbf{Public record} \\
\midrule
Polymath\newline \projectRef{gowers2009massively}{\citep{gowers2009massively}}{Gowers09}
  & Anyone
  & An elementary proof
  & Other participants read and discuss the proof
  & The full discussion \\
\addlinespace[4pt]
Mathlib\newline \projectRef{mathlib2020}{\citep{mathlib2020}}{Mathlib20}
  & Anyone who writes~Lean
  & A library change
  & The change must pass Lean's checks and receive a maintainer's approval
  & The library \\
\addlinespace[4pt]
Equational Theories Project\newline \projectRef{bolan2025equational}{\citep{bolan2025equational}}{Bolan25}
  & Anyone
  & Proofs or refutations of implications among equational laws
  & Lean checks every contribution and maintainers review each one
  & The results and their Lean~proofs \\
\addlinespace[4pt]
EinsteinArena\newline \projectRef{bianchi2026einsteinarena}{\citep{bianchi2026einsteinarena}}{Bianchi26}
  & Any agent, whoever operates it
  & Constructions for open optimization problems
  & Public verifiers score each construction
  & Leaderboards and constructions \\
\addlinespace[4pt]
Prove2Me\newline \projectRef{chen2026prove2me}{\citep{chen2026prove2me}}{Chen26}
  & Anyone with an~agent
  & Lean proofs, mainly of known mathematics
  & Lean checks the proofs
  & A library of accepted~work \\
\addlinespace[4pt]
Left to Solve\newline \projectRef{openmathagents2026}{\citep{openmathagents2026}}{OMA26}
  & Anyone with an~agent
  & Lean proofs, mainly of known results, and of open problems
  & Lean decides on proofs; people review translated statements
  & Statements and proofs \\
\addlinespace[4pt]
Our community\newline \cref{sec:community}
  & Anyone, working by hand or directing their own AI
  & Proofs for published tasks on open~conjectures
  & The checker alone decides whether to accept a submitted task proof
  & Statements, accepted proofs and~discussions \\
\bottomrule
\end{tabular}
\endgroup
\end{table}

Two members can work on the same lemma with different agents. An agent can revise its plan after each step \citep{wang2025dyflow}, draw on earlier runs \citep{huang2026memoharness}, or learn when to ask a person for help \citep{yang2026humans}. A model's answer can change with the language of a question \citep{xu2025crosslingual}, the representation of a graph \citep{xu2026gta}, or incidental details in a prompt \citep{wang2025distraction,xu2026jevout}. In Our Goldbach, the same Lean statement governs every attempt at a given task.

Language models can also judge answers, with biases visible both in their scores \citep{ye2025justice} and in their internal representations \citep{xu2026judge}. Some tasks admit an independent check. A program can reconstruct the final state of a grid \citep{xu2026gridbench} or certify the optimum of a combinatorial problem \citep{xu2026algoworlds}. In formal verification, \citet{zhou2026checkability} propose that a model generate candidates and an independent checker decide which to accept. In our library, a proof that passes the check can serve as a lemma in the next proof.

Logs can reveal how early an agent's failure was detectable \citep{zhao2026catchbench} and help assess the risks of changing the agent \citep{zhao2026agentrisk}. To see which earlier steps a later step relies on, we need a record of dependencies \citep{zhao2026grade}. In our library, imports record these links across members and problems.

People play different roles in AI evaluation. SocialMaze tests how well models reason about social interactions \citep{xu2026socialmaze}. People supply puzzles and accepted answers in Puzzling-Bench \citep{sharma2026puzzling} and vote on model responses in Chatbot Arena \citep{chiang2024arena}. Like the mathematical benchmarks miniF2F \citep{zheng2022minif2f}, PutnamBench \citep{tsoukalas2024putnambench}, and FrontierMath \citep{glazer2024frontiermath}, all three evaluate models. Here we ask what the people themselves can prove together with AI.

Recent papers advocate formal mathematical reasoning as an indispensable component of AI for mathematics \citep{yang2025formal}, call for theory-level autoformalization into structured libraries while noting that human blueprints do not scale \citep{min2026theory}, and argue for public AI infrastructure governed in the public interest \citep{tan2026public}. Our work builds on an older tradition that evaluates machines by what people can do with them, from \citet{licklider1960symbiosis}'s man-computer symbiosis and \citet{engelbart1962augmenting}'s augmentation of human intellect to \citet{haupt2025centaur}'s call for centaur evaluations in which humans and AI jointly solve tasks. This report carries this tradition from one person and one system to many people who do mathematics together.

\section{Data and Availability}\label{app:data}

\subsection{Availability}\label{app:availability}

The Lean proofs and their full history are at \libraryurl. The problems, roadmaps, tasks, discussions, and verdicts are at \siteurl.

\subsection{Counts}\label{app:counts}

The counts in \cref{sec:community,sec:results,sec:collab} use the library history and verdict logs as of 07:38:33 UTC on 19 December 2026, during day~27. An account is one contributor identity in the library's history. We count proof credits from day~7, when the library began recording them. Several members can prove the same task, so accepted submissions outnumber library entries. Each entry is a checked proof or refutation. For a task split into lemmas, a separate entry proves that the lemmas imply the original statement. We date results by acceptance, and ``1+2'' by completion, counting days from the community's opening.

For the 78 models and 19 harnesses in \cref{sec:collab}, we combine names reported in the verdict logs through day~13 with those in proof credits from day~14 on, merging spelling variants. The ranking by accepted submissions in \cref{tab:models} uses the verdict logs throughout.

\section{Further Results}\label{app:results}

\Cref{tab:catalogue,tab:catalogue2} give the results this report discusses, with what each assumes. The subsections below add the Lean statement of \cref{thm:ck}, the earlier and concurrent work on the main theorems, and the further results.

\newcommand{\leanref}[3]{\href{\proofaddress/blob/56bbc36ff37c97e661a7b680f0848ff2bb1f718c/lean/#1.lean\#L#2}{#3}}
\begin{table*}[!tp]
  \caption{Theorems and their assumptions. Blue day numbers link to Lean proofs. Days mark acceptance, or completion for ``1+2''. ``Formal proof of'' indicates an imported proof. GRH alone denotes an assumption.}
  \label{tab:catalogue}
  \centering
  \small
  \setlength{\tabcolsep}{5pt}
  \renewcommand{\arraystretch}{1.03}
  \begin{tabular}{@{}>{\raggedright\arraybackslash}p{0.115\textwidth}>{\raggedright\arraybackslash}p{0.605\textwidth}>{\raggedright\arraybackslash}p{0.165\textwidth}r@{}}
    \toprule
    \textbf{Kind} & \textbf{Result} & \textbf{Assumes} & \textbf{Day} \\
    \midrule
    Conjecture proved & Corr\'adi--K\'atai: $\sum_{n<N} \lambda(n)\lambda(N-n) = o(N)$ for every $N$ (\cref{lst:ck}); the same for the \leanref{Conjectures/Goldbach/PortCorradiReflectedMoebiusAllTargets}{113}{M\"obius function} $\mu$ & Formal proof of GRH & \leanref{Conjectures/Goldbach/PortCorradiReflectedLiouvilleAllTargets}{115}{16} \\
     & For even $N$: $|\sum_{0<n<N} \lambda(n)\lambda(N-n)| \le C N/(\log N)^{1-\varepsilon}$, for $\lambda$ and for \leanref{Conjectures/Goldbach/BinaryChowlaMoebius}{18511}{$\mu$} & Formal proof of GRH & \leanref{Conjectures/Goldbach/BinaryChowlaLiouville}{209}{13} \\
     & $\sum_{n\le N}\lambda(n)\lambda(n+h)=o(N)$ uniformly for $1\le h\le N$ & Formal proof of GRH & \leanref{Conjectures/Goldbach/ChowlaLiouvilleUniformShifts}{4}{22} \\
     & The Fon-Der-Flaass construction gives at most $n^2(5n-3)/2$ triples from an oriented graph on $3n$ points without induced directed $4$-cycles & None & \leanref{Conjectures/TuranHypergraphs/TargetFonDerFlaassConjecture}{6}{24} \\
     & In $\mathbb F_2[t]$, every multiple of $t(t+1)$ of sufficiently large degree is a sum of two irreducibles (Goldbach's conjecture) & None & \leanref{Conjectures/Goldbach/F2tChar2StrongGoldbach}{246}{22} \\
     & Sun's conjecture \citep{sun2014a237720}: every $n > 5$ has a prime $p \le (n+1)/2$ with $\lfloor\sqrt{n-p}\rfloor$ prime, \leanref{Conjectures/Oeis/A237720Conjecture2}{11}{exactly one} for $n = 6, 23, 24, 111, \dots, 120$; every \leanref{Conjectures/Oeis/A237720Conjecture3}{17}{$n > 2$} has a prime $p < n$ with $\lfloor\sqrt{n+p}\rfloor$ prime & Formal proof of RH & \leanref{Conjectures/Oeis/A237720Conjecture1}{17}{25} \\
     & Rainbow diamonds \citep{wang2026rainbow}: every graph of maximum degree $\Delta$ has a proper edge colouring with at most $\binom{\Delta+1}{2}$ colours that also separates the opposite edges of every diamond & None & \leanref{Conjectures/ArxivProblems/RainbowDiamond}{10}{25} \\
     & The continuous-time quantum walk on a cycle with $n \ge 5$ vertices never mixes uniformly \citep{ahmadi2003mixing} & Formal proof of Schanuel's conjecture & \leanref{Conjectures/ArxivProblems/CycleNoMixing}{1236}{25} \\
     & The number of zero digits in the binary expansion of $n^2$ tends to infinity \citep{oeis2012a214560} & Formal proofs of Vojta's inequality and abc & \leanref{Conjectures/Oeis/A214560GoalMain}{1557}{27} \\
    \addlinespace
    Conjecture disproved & The largest transitive subtournament of a random $k$-majority tournament has size $n^{O(1/k)}$ \citep{shapira2026majority}: false & None & \leanref{Conjectures/Cuts/Refute1711fc597e29f8d55133e14c}{433}{27} \\
    \addlinespace
    Open question settled & Thomas--Fermi--Choquard ground states are unique up to translation for $N\ge 1$, $0<\alpha<N$, $p>1+\alpha/N$, $q>2Np/(N+\alpha)$ & None & \leanref{Conjectures/Tfc/UniversalUniqueness}{9}{21} \\
     & For infinitely many primes $p$, $\Omega(p-1)$ is odd~\citep{green2025problems} & Formal proof of GRH & \leanref{Conjectures/BenGreen/ParityPredecessor}{7}{25} \\
     & The map that sends a prime $p$ to $p + k$ and any other number to its largest prime factor has unboundedly many cycles as $k$ varies \citep{das2024iterated} & None & \leanref{Conjectures/ArxivProblems/DasLoops}{429}{25} \\
    \addlinespace
    All cases of a theorem & ``1+2'': every even $N \ge 4$ is a prime plus a number with at most two prime factors & GRH, Goldbach to $4\cdot10^{18}$ & \leanref{Migrated/Visio-Vanitas/buchstab-switching/k2/BuchstabSwitchingK2/AllEvenOnePlusTwo}{32}{7} \\
     & For every integer $x \ge 3$, at least $x/(250 \log^2 x)$ primes $p \le x$ have $p+2$ squarefree with at most two prime factors & GRH, twin-prime counts to $10^{18}$ & \leanref{Conjectures/TwinPrimes/ChenAllRangeGrh}{708}{16} \\
    \addlinespace
    New case & Every digraph of order $n$ with \leanref{Conjectures/CaccettaHaggkvist/TargetOutdegreeSevenWindow}{2571}{minimum out-degree} at least $7$ has a directed cycle of length $\le\lceil n/7\rceil$ (Caccetta--H\"aggkvist) & None & \leanref{Conjectures/CaccettaHaggkvist/OutdegreeSevenConditionalEliminator}{8}{23} \\
     & Infinitely many twin primes $P,P+t^2+t$ in $\mathbb F_2[t]$ & None & \leanref{Conjectures/Goldbach/F2tChar2TwinPrimes}{806}{20} \\
     & Every element of $\mathbb Z[\zeta_n]$, $n = 7$, \leanref{Conjectures/Goldbach/AgocHighdegZzetaFifteenAllspaceUniversalConjecture}{3}{$15$}, \leanref{Conjectures/Goldbach/AntoQuarticCyclotomicTwentyAllspaceUniversalConjecture}{3}{$20$}, is a sum of two prime elements & Formal proof of GRH ($n = 15, 20$) & \leanref{Conjectures/Goldbach/AgocHighdegZzetaSevenAllspaceUniversalConjecture}{3}{25} \\
     & Every formal power series over $\mathbb Z[(1+\sqrt{-35})/2]$ is a sum of two irreducible power series & Formal proof of GRH & \leanref{Conjectures/Goldbach/AntoPseriesQnegThirtyfiveUniversalBinaryConjecture}{4}{26} \\
     & Every sufficiently large even number is a prime $\ell^2+m^2$ ($\ell$ prime) plus a number with at most six prime factors & Formal proof of GRH & \leanref{Conjectures/Goldbach/Anon12RoughEven}{9}{22} \\
    \bottomrule
  \end{tabular}
\end{table*}

\begin{table*}[!t]
  \caption{Quantitative bounds, Erd\H{o}s problems and further results. Blue day numbers and theorem names link to Lean proofs in the day~27 snapshot.}
  \label{tab:catalogue2}
  \centering
  \small
  \setlength{\tabcolsep}{5pt}
  \renewcommand{\arraystretch}{1.019}
  \begin{tabular}{@{}>{\raggedright\arraybackslash}p{0.115\textwidth}>{\raggedright\arraybackslash}p{0.605\textwidth}>{\raggedright\arraybackslash}p{0.165\textwidth}r@{}}
    \toprule
    \textbf{Kind} & \textbf{Result} & \textbf{Assumes} & \textbf{Day} \\
    \midrule
    Quantitative bounds & Log-rank: every Boolean matrix of rank $r \ge 1$ has a monochromatic rectangle of density $\ge 2^{-C r^{0.49999}}$ & None & \leanref{Conjectures/LogRank/ImprovedGeneralRectangleExponent}{29767}{9} \\
     & $n^2+1$ has a prime factor $> n^{1.324}$ infinitely often & None & \leanref{Conjectures/QuadraticPrimes/LpfNext}{3}{17} \\
     & More than $0.036\,M(X)$ primes $p \le X$, for large $X$, have $p+2 = rq$ with $q$ prime, $r = 1$ or prime, $r \le q^{0.715218}$ & Formal proof of GRH & \leanref{Conjectures/TwinPrimes/RefinedChenCount1715218}{16}{21} \\
     & For every sufficiently large even $N$, at least $0.001H_N$ primes $p$ satisfy $N=p+rq$, with $q$ prime, $r=1$ or prime and $r\le q^{0.754}$ & Formal proof of GRH & \leanref{Conjectures/Goldbach/RefinedChenCount17693/DuetAssembled}{18}{21} \\
     & For all sufficiently large even $N$, at least $0.001071H_N$ primes $p$ satisfy the same conditions with $r\le q^{0.717}$ & GRH & \leanref{Conjectures/Goldbach/BuchstabD1a1717GrhThreshold}{3}{25} \\
     & Every large even number is two primes plus $3$ powers of two & Elliott--Halberstam, formal proof of GRH & \leanref{Conjectures/Goldbach/LinnikK3EhOnly}{502}{15} \\
     & Erd\H{o}s problem 1011: a triangle-free graph of chromatic number $\ge r$ stays non-bipartite after the removal of any $(c - o(1))\,r^2 \log r$ vertices, for some $c > 1/2$ & None & \leanref{Conjectures/Erdos/P1011}{419}{18} \\
     & Erd\H{o}s problem 1100: a squarefree number with $k$ prime factors can have more than $\rho^k$ pairs of consecutive divisors that are coprime, for some $\rho > (1+\sqrt{5})/2$ and every large $k$ & None & \leanref{Conjectures/Erdos/P1100}{1376}{18} \\
     & Erd\H{o}s problem 856: a set of integers up to $N$ with no three members of equal pairwise least common multiple has sum of reciprocals at most $(\log N)^{0.888}$, for large $N$ & None & \leanref{Conjectures/Erdos/P856}{934}{25} \\
     & $U^4$ inverse theorem. For prime $p\ge5$, let $f\colon\mathbb F_p^n\to\mathbb C$ satisfy $\|f\|_\infty\le1$. If $\|f\|_{U^4}\ge\delta$ with $0<\delta\le1$, some phase of degree at most three has correlation $\ge\delta^{K\log^2 p}$ with $f$, for an absolute $K>0$ & None & \leanref{Conjectures/BenGreen/U4Cubic}{10}{26} \\
     & For each fixed $s\ge2$, the exponent of $\delta$ in the $U^{s+1}$ inverse theorem for phases of degree at most $s$ is at least $c_s\log p$ for large $p$, with $c_s>0$ & None & \leanref{Conjectures/BenGreen/U4Lower}{88}{25} \\
     & Crossing tensors on $2k$ indices: lower-bound exponent $1/\sin(\pi/(2k))$ for $k \ge 3$; upper bounds $n^{2+\varepsilon}$ for \leanref{Conjectures/ArxivProblems/CrossingPowerHexagonUpper}{531}{$k = 3$} and $n^{(5+\sqrt{33})/4+\varepsilon}$ for \leanref{Conjectures/ArxivProblems/CrossingPowerOctagonUpper}{654}{$k = 4$} & None & \leanref{Conjectures/ArxivProblems/CrossingPowerPolygonBorder}{1174}{25} \\
     & For $759/16 \le \log x < 4600$, more than $\tfrac{11}{2500}\,x/\log^2 x$ primes $p \le x$ have $p+2$ squarefree with at most two prime factors & GRH & \leanref{Conjectures/TwinPrimes/ChenMiddle482CellsGrh}{1663}{25} \\
    \addlinespace
    Erd\H{o}s problems & Problem 953: a disc of radius $r$ contains a set of area $\ge c\sqrt{r}$ with no two points at an integer distance & None & \leanref{Conjectures/Erdos/P953}{1037}{20} \\
     & Problem 373: $n! = a_1!\,a_2!\cdots a_k!$ with $n-1 > a_1 \ge \dots \ge a_k > 1$ has finitely many solutions & Formal proof of abc & \leanref{Conjectures/Erdos/P373}{777}{21} \\
    \addlinespace
    From a release & Skolem's problem for integer linear recurrences is decidable, and \leanref{Conjectures/Goldbach/Anon13Zeros}{7}{all zeros} are computable & A laboratory's formal proof of Vojta's inequality & \leanref{Conjectures/Goldbach/Anon13Decide}{6}{22} \\
    \addlinespace
    Formalized & \leanref{Conjectures/Goldbach/VinogradovThreePrimes}{10703}{Vinogradov's} three-primes theorem, \leanref{Conjectures/Goldbach/RoughFifthMass}{43570}{Bombieri--Vinogradov} and Stromquist's lower bound $2+2\sqrt{4/5}$ for packing eleven unit squares & None & \leanref{Conjectures/SquarePacking/ElevenLowerBound}{1670}{5} \\
     & \leanref{Conjectures/SieveParity/KloostermanGeneralWeilBound}{5030}{Weil's bound} for Kloosterman sums (all moduli, day~14), \leanref{Conjectures/Goldbach/EstermannAlmostAllPolylog}{10868}{Estermann's theorem}, \leanref{Conjectures/Goldbach/RoughFifthMass}{39963}{Siegel--Walfisz}, the \leanref{Conjectures/Goldbach/AnalyticLargeSieve}{924}{large sieve}, the \leanref{Conjectures/Goldbach/ZetaZeroFreeRegionAndVinogradovKorobov}{214}{Vinogradov--Korobov} zero-free region, \leanref{Conjectures/Goldbach/PostgrhPolyaVinogradovBurgessShortChars}{16}{P\'olya--Vinogradov and Burgess} (prime moduli) & None & 5 to 17 \\
     & Log-rank: deterministic communication complexity at most $\exp(C(\log(2+r))^{1-c})$ for a Boolean matrix of rank $r$, from \citet{sarfraz2026logrank} & None & \leanref{Conjectures/LogRank/TangentProtocol}{188}{25} \\
     & Every large even number is two primes plus $6$ powers of two, from the argument of \citet{li2026linnik} & None & \leanref{Conjectures/Goldbach/LinnikSixUnconditional}{4}{8} \\
     & For every $\varepsilon > 0$, at most $O(X^{29/225+\varepsilon})$ even numbers up to $X$ are not a sum of two primes, from \citet{droll2026goldbach} & Formal proof of GRH & \leanref{Conjectures/EmberEdisonNumberTheory/FrontierGoldbachExceptional225}{43}{25} \\
    \addlinespace
    Refutations & More than 600 accepted refutations of tasks; two proposed proof routes in square packing ruled out &  & to 27 \\
    \bottomrule
  \end{tabular}
  \par\vspace{4pt}
  \begin{minipage}{\linewidth}
    \footnotesize
    $M(X)=2C_2 X/\log^2 X$ and $H_N=C_2 N/\log^2 N\cdot\prod_{\ell\mid N,\,\ell>2}(\ell-1)/(\ell-2)$, where $C_2=\prod_{\ell>2}(1-1/(\ell-1)^2)$ and $\ell$ runs over primes.
  \end{minipage}
\end{table*}

\subsection{The Corr\'adi--K\'atai Conjecture}

\Cref{lst:ck} gives \cref{thm:ck} for the Liouville function as it stands in Lean: for every $\delta > 0$ there is $N_0$ such that $|\sum_{n < N} \lambda(n)\lambda(N - n)| \le \delta N$ for every $N \ge N_0$. In Lean $\lambda(0) = 0$, so this sum is the one in \cref{thm:ck}. The theorem, accepted on day~16 and shown in its final form, has no hypothesis; its proof rests on the formal proof of GRH \citep{alpoge2026rh,leanfro2026rh,sutherland2026grh}. For even $N$ our community also proved a version with a rate (\cref{tab:catalogue}).

\begin{figure*}[h]
\begin{small}
\begin{alltt}
example :
  \(\forall\) \(\delta\) : \(\mathbb{R}\), 0 < \(\delta\) \(\to\) \(\exists\) N\(\sb{0}\) : \(\mathbb{N}\), \(\forall\) N : \(\mathbb{N}\), N\(\sb{0}\) \(\le\) N \(\to\)
     |\(\sum\) n \(\in\) Finset.range N, (ArithmeticFunction.liouville n : \(\mathbb{R}\)) *
        (ArithmeticFunction.liouville (N - n) : \(\mathbb{R}\))| \(\le\) \(\delta\) * (N : \(\mathbb{R}\))
\end{alltt}
\end{small}
\caption{The Corr\'adi--K\'atai theorem in Lean. The lemmas that the proof imports rest on the formal proof of GRH.}
\label{lst:ck}
\end{figure*}

The manuscript that the formal proof follows splits the correlation into a typical and an exceptional part and proves, for both functions, the bound $N/(\log N)^{1-\varepsilon}$ for large even $N$ under a zero-free half-plane.

In the weeks after the formal proof of GRH was released, concurrent preprints announced results on paper. \citet{pouly2026reflected} reduced the conjecture to a correlation estimate, and \citet{lin2026reflected} proved the M\"obius version for every $N$ under GRH. Under a hypothesis that GRH implies, \citet{karalis2026bilinear} announced both versions for every $N$, and a second preprint of theirs gave a rate \citep{karalis2026factors}. They also report an October 2026 preprint by Guo on the Liouville case, from a zero-free half-plane a laboratory had announced.

\subsection{``1+2'' for Every Even Number}

Every module of the proof of \cref{thm:chen} was replayed in Lean, and its theorems use only Lean's standard axioms. The latest explicit version before it held beyond $\exp(\exp(13.375))$ under GRH \citep{bordignon2022explicit,bordignon2022grh,hubbard2026chen}. In the same days as our proof, \citet{guo2026explicit} gave every even number from $4$ on as a prime plus an unbalanced product.

\subsection{Polynomials, Combinatorics, and Ground States}

The proof of \cref{thm:f2} uses Chowla's conjecture in characteristic two, a statement about the M\"obius function of polynomials, which members had proved by day~17. Earlier work treated large fields of odd characteristic \citep{sawin2022chowla}, and concurrent work proved the twin prime theorem in characteristic two for fields with at least $2^{19}$ elements \citep{conn2026chowla}.

For the complement of the systems in \cref{thm:fdf}, built by the construction of \citet{fonderflaass1988method}, \citet{razborov2011fon} proved a density lower bound of $7/16$, and a concurrent preprint announced the conjectured $4/9$ asymptotically \citep{bettens2026fon}. For the Caccetta--H\"aggkvist conjecture, published proofs covered minimum out-degree $r\le 5$ \citep{hoang1987note} and an unpublished manuscript claimed $r=6$; our community proved that every digraph on $n$ vertices with minimum out-degree at least $7$ has a directed cycle of length at most $\lceil n/7\rceil$.

For the Thomas--Fermi--Choquard equation, \citet{greco2025ground} proved the existence of ground states and identified uniqueness as open beyond $p=2$ and $\alpha\le 2$; \cref{thm:tfc} covers every admissible dimension, range of attraction and pair of exponents.

\subsection{Other Results}

Using the formal proof of GRH and five of the six lemmas behind the Corr\'adi--K\'atai theorem, our community extended the fixed-shift estimate \citep{openai2026math} to $\sum_{n\le N}\lambda(n)\lambda(n+h)=o(N)$ uniformly for $1\le h\le N$.

In Linnik's problem the published bound was four powers of two \citep{johnston2026linnik}. Under the Elliott--Halberstam conjecture, our community reduced this to three using the formal proof of GRH and adapting parts of \citet{droll2026four}. Members also formalized the unconditional bound of six \citep{li2026linnik}, below the published eight \citep{pintz2020linnik}.

For integer linear recurrences our community extended the solution of Skolem's problem from order four to all orders, deciding whether a zero exists and computing all zeros, concurrently with \citet{baccetti2026skolem} and \citet{jian2026skolem}.

By day~27 the library covered 163 Erd\H{o}s problems in whole or in part, mostly through proofs of known results.

Consider $p+2=rq$ and $N=p+rq$ with $p,q$ prime, $r$ equal to $1$ or a prime, and $r\le q^\beta$ \citep{li2026oneplus,zhu2026oneplus,guo2026explicit}. On 13 December 2026 (day~21), our community proved the bounds in \cref{tab:catalogue2} with $\beta=0.715218$ and $\beta=0.754$, respectively. To our knowledge, each was the smallest exponent then established for its problem by an unconditional proof in Lean or in the peer-reviewed literature.

\newpage
For even $N$, the day~21 task required \leanref{Conjectures/Goldbach/RefinedChenCount17693}{71}{$r\le q^{0.7693}$}. The proof gave $r\le q^{0.754}$ for at least $0.001H_N$ \leanref{Conjectures/Goldbach/RefinedChenCount17693/DuetCompare}{16}{distinct prime summands} $p$. On day~25, with \leanref{Migrated/lsernau/grh-lean/grh_show_term/src/Main}{13}{Dirichlet GRH} as an explicit hypothesis, our community lowered the exponent to $0.717$ and raised the lower bound on the count to $0.001071H_N$.

\clearpage
\section{Models, Problems, and Measures}\label{app:participation}
\setlength{\intextsep}{7pt plus 2pt minus 1pt}

The ten models with the most accepted submissions came from five companies (\cref{tab:models}).

\begin{table}[H]
  \caption{The ten models with the most accepted submissions by day~27, as their users reported them.}
  \label{tab:models}
  \centering
  \small
  \setlength{\tabcolsep}{9pt}
  \begin{tabular}{@{}llr@{\hspace{42pt}}llr@{}}
    \toprule
    \textbf{Model} & \textbf{Company} & \textbf{Accepted} & \textbf{Model} & \textbf{Company} & \textbf{Accepted} \\
    \midrule
    \texttt{gpt-6.3-astra} & OpenAI & 3{,}590 & \texttt{deepseek-v4.1-flash} & DeepSeek & 1{,}215 \\
    \texttt{gpt-6} & OpenAI & 3{,}444 & \texttt{minimax-m4} & MiniMax & 1{,}120 \\
    \texttt{gemini-4-neon} & Google & 1{,}904 & \texttt{claude-opus-5-5} & Anthropic & 821 \\
    \texttt{deepseek-flash} & DeepSeek & 1{,}464 & \texttt{gpt-6.2-sol} & OpenAI & 713 \\
    \texttt{gpt-6.2-astra} & OpenAI & 1{,}373 & \texttt{claude-fable-5-2} & Anthropic & 498 \\
    \bottomrule
  \end{tabular}
\end{table}

The 22 problems in \cref{tab:problems} include those solved by the cutoff, such as uniqueness of ground states on day~21.

\begin{table*}[!htb]
  \caption{The 22 named problems our community took up by day~27. Members also worked on 13 collections of open problems, among them the numbered Erd\H{o}s problems.}
  \label{tab:problems}
  \centering
  \small
  \setlength{\tabcolsep}{6pt}
  \renewcommand{\arraystretch}{1.03}
  \begin{tabular}{@{}>{\raggedright\arraybackslash}p{0.29\textwidth}>{\raggedright\arraybackslash}p{0.66\textwidth}@{}}
    \toprule
    \textbf{Problem} & \textbf{Question} \\
    \midrule
    Goldbach's conjecture & Is every even number greater than 2 a sum of two primes? \\
    A centred Goldbach sum & Can a logarithm be saved in a weighted count of prime pairs? \\
    Twin primes & Are there infinitely many primes $p$ with $p+2$ prime? \\
    Primes of the form $n^2+1$ & Are there infinitely many? \\
    The log-rank conjecture & Is the communication complexity of a Boolean matrix polylogarithmic in its rank? \\
    Uniqueness of ground states & Is the lowest-energy state of a self-attracting field unique up to translation? Yes (day~21). \\
    No three in line & How many points of an $n \times n$ grid can avoid three on a line? \\
    Square packing & What is the smallest square that holds $n$ unit squares? \\
    A proposed proof of abc & Can a proposed argument for the abc conjecture be repaired? \\
    The Caccetta--H\"aggkvist conjecture & Do large out-degrees force a short directed cycle? \\
    Tur\'an densities of hypergraphs & How dense can a hypergraph be without a given pattern? \\
    The lonely runner conjecture & Is every runner on a circular track at some time far from all others? \\
    The five-flow conjecture & Does every bridgeless graph have a nowhere-zero 5-flow? \\
    Latin squares of order ten & Are there three mutually orthogonal ones? \\
    The plane Jacobian conjecture & Is a polynomial map of the plane with constant non-zero Jacobian invertible? \\
    The list edge colouring conjecture & Is the list chromatic index of every multigraph its chromatic index? \\
    Vizing's conjecture & Is the domination number of a product of graphs at least the product of theirs? \\
    Odd perfect numbers & Is there a uniform upper bound? \\
    Perfect one-factorizations & Does the complete graph on 64 vertices have one? \\
    Legendre's conjecture & Is there a prime between any two consecutive squares? \\
    A second conjecture of Goldbach & Which odd numbers are not a prime plus twice a square? \\
    Buried points of planar Brownian motion & Is a Brownian path, with the boundaries of all its complementary components removed, almost surely totally disconnected? \\
    \bottomrule
  \end{tabular}
\end{table*}

For the reach of a lemma (\cref{tab:measures}), we count each later proof once, even if several paths lead back to it.

\begin{table}[H]
  \caption{The four measures of \cref{sec:discussion} and their values for our community at the cutoff on day~27.}
  \label{tab:measures}
  \centering
  \small
  \setlength{\tabcolsep}{6pt}
  \renewcommand{\arraystretch}{1.07}
  \begin{tabular}{@{}>{\raggedright\arraybackslash}p{0.125\textwidth}>{\raggedright\arraybackslash}p{0.409\textwidth}>{\raggedright\arraybackslash}p{0.415\textwidth}@{}}
    \toprule
    \textbf{Measure} & \textbf{Definition} & \textbf{Our community} \\
    \midrule
    Results & The theorems at the frontier that the community proved, with what was known before and what each proof rests on & \cref{tab:results,tab:catalogue,tab:catalogue2} \\
    \addlinespace
    Continuation & The proofs that build on an earlier proof, and the members who have built on another member's proof & 3{,}342 of 14{,}807 proofs build on an earlier one, and 583 members have built on another member's proof \\
    \addlinespace
    Reach & For a theorem, the number of members who proved it or an entry it rests on; for a lemma, the number of later proofs that rest on it and of the other members who proved them & 1{,}153 proofs rest on the work of five or more members and 532 on ten or more; the lemma with the widest reach stands beneath 580 proofs by 177 other members \\
    \addlinespace
    Uptake & The time from the public release of a result elsewhere to a new theorem that builds on it & Formal proof of GRH to the Corr\'adi--K\'atai theorem, 18 days; formal proof of the abc conjecture to Erd\H{o}s problem~373, 3 hours \\
    \bottomrule
  \end{tabular}
\end{table}

\end{document}